\documentclass[11pt,letterpaper]{article}
\usepackage[margin=1.04in]{geometry}
\usepackage[T1]{fontenc}
\usepackage{newtxtext}
\usepackage{microtype}
\usepackage[hyphens]{url}
\usepackage{graphicx}
\usepackage{xcolor}
\usepackage{natbib}
\usepackage{caption}
\usepackage{placeins}
\usepackage{needspace}
\usepackage{amsmath,amssymb,amsthm,mathtools}
\usepackage{array}
\usepackage{booktabs}
\usepackage{subcaption}
\usepackage{algorithm}
\usepackage{algpseudocode}
\algrenewcommand{\algorithmicrequire}{\textbf{Input:}}
\algrenewcommand{\algorithmicensure}{\textbf{Output:}}
\usepackage{hyperref}
\hypersetup{
  colorlinks=true,
  linkcolor=blue!40!black,
  citecolor=blue!40!black,
  urlcolor=blue!40!black,
  bookmarksnumbered=true,
  pdftitle={A Minimax Theory for Strictly Feasible Reinforcement Learning in Factored CMDPs},
  pdfauthor={Chenbei Lu}
}

\newtheorem{assumption}{Assumption}

\newtheorem{lemma}{Lemma}
\newtheorem{proposition}{Proposition}
\newtheorem{theorem}{Theorem}
\newtheorem{corollary}{Corollary}
\newtheorem{remark}{Remark}

\newcommand{\Sset}{\mathcal S}
\newcommand{\Aset}{\mathcal A}
\newcommand{\Xset}{\mathcal X}

\newcommand{\Uset}{\mathcal U}

\newcommand{\PiSet}{\Pi}
\newcommand{\E}{\mathbb E}
\newcommand{\Prob}{\mathbb P}
\newcommand{\one}{\mathbf 1}
\newcommand{\TV}{\mathrm{TV}}

\title{A Minimax Theory for Strictly Feasible\\
Reinforcement Learning in Factored CMDPs}
\author{Chenbei Lu\\[2pt] \normalsize Cornell University\\
  \normalsize\href{mailto:chenbei.lu@cornell.edu}{chenbei.lu@cornell.edu}}
\date{}

\begin{document}
\maketitle

\begin{abstract}
Strict feasibility in constrained reinforcement learning requires the learned policy to satisfy the original constraints in the true environment. In a factored constrained Markov decision process (CMDP), a straightforward approach estimates every local transition factor at the high accuracy needed to certify this guarantee, which is wasteful when some factors affect reward but cannot affect any constraint. We show that the additional sample cost of strict feasibility can be localized to the constraint-relevant dynamics. Given the known factorization and a prescribed local policy class, we trace how each constraint is influenced through the dynamics and the policy, separating constraint-relevant transition rows from reward-only rows. Our algorithm, \emph{Slater-Cone Tightened Learning}, estimates constraint-relevant rows at the stricter accuracy required for feasibility and reward-only rows at the standard accuracy sufficient for reward optimization, then plans in a tightened empirical CMDP. Under a Slater condition, it returns a policy that is feasible in the true CMDP and $\epsilon$-optimal within the prescribed class, and matching upper and lower bounds show that the extra cost of strict feasibility scales with the number of constraint-relevant rows rather than the full factored model. In IEEE-14 storage control, the localized schedule meets a joint feasibility and reward target at budgets where uniform sampling with the same planner does not.
\end{abstract}

\section{Introduction}
\label{sec:introduction}
Constrained reinforcement learning seeks policies that maximize cumulative reward subject to bounds on expected cumulative costs. These bounds arise in energy systems, network scheduling, risk-sensitive decision making, and safe autonomy \citep{altman1999constrained,garcia2015safe,mao2016resource,chow2017risk,vazquez2019review,lu2024storage}. We study \emph{strict feasibility}: the learned policy must meet the original expected-cost bounds in the true environment.

Factored dynamics allow a learner to estimate local transition tables instead of a model over all joint state--action pairs \citep{kearns1999efficient,boutilier2000stochastic,guestrin2003efficient,chen2021factored,lu2025approx}. To ensure strict feasibility, generative-model methods can tighten the empirical constraints to account for estimation error \citep{vaswani2022cmdp}. When the Slater margin is small, this approach calls for more accurate estimates of constraint values than of reward. Applying a single precision target to a factored model would require learning every local row at that finer scale.

Consider a scheduler that earns reward for serving all queues but faces a congestion limit at one bottleneck. An arrival process at a remote queue can matter for reward without affecting the bottleneck. Whether it affects the constraint depends on more than the one-step cost: traffic from that queue could reach the bottleneck later, or its state could change a scheduling decision.

We trace these dependencies backward from each constraint through the transition and policy scopes. The resulting sets of factors are the \emph{closed-loop constraint-influence cones}. Our main result shows that only the transition rows in these cones need to be learned at the Slater-sensitive precision.

We isolate the cost of learning the dynamics by taking the scopes and the reward and cost tables as known. The learner can query individual unknown transition rows and is given a valid lower bound on the Slater margin. We compare against the best feasible mixture of a fixed library of local policies: the policy draws a controller once, at time zero, and follows it throughout. We assume the learner can evaluate each controller exactly in the empirical model.

Let \(D_{\rm safe}\) count the transition rows of factors in at least one constraint cone, and let \(D_{\rm perf}\) count the remaining rows of factors in the reward cone. Both counts are determined by the known scopes. Up to logarithmic factors, our matching upper and lower bounds give the transition-sample complexity
\begin{equation}
\label{eq:intro-main-rate}
\widetilde{\Theta}\!\left(
\frac{D_{\rm perf}}{(1-\gamma)^3\varepsilon^2}
+
\frac{D_{\rm safe}}{(1-\gamma)^5\varepsilon^2\zeta^2}
\right),
\end{equation}
where \(\gamma\) is the discount factor, \(\varepsilon\) is the target reward accuracy, and \(\zeta\) is the given lower bound on the Slater margin. Under the conditions of Theorems~\ref{thm:fixed-upper} and~\ref{thm:dimension-lower}, this is the worst-case sample complexity of finding a feasible, \(\varepsilon\)-optimal policy within the prescribed class. If the constraint cones cover all factors, the second term scales with the full model; otherwise only rows in those cones incur the Slater-dependent cost.

\paragraph{Related literature and positioning.}
Finite-sample CMDP analyses distinguish policies that are feasible in the true model from those that are feasible only up to a tolerance \citep{hasanzadezonuzy2021safety,bai2022zero,vaswani2022cmdp}. In the tabular setting, \citet{vaswani2022cmdp} show that relaxed feasibility has the ordinary MDP transition scale, whereas strict feasibility has the minimax rate \(\widetilde{\mathcal O}(SA/((1-\gamma)^5\varepsilon^2\zeta^2))\). Strict feasibility has also been studied with function approximation under local or generative access \citep{tian2024confident,liu2026linear} and with online access in episodic tabular CMDPs \citep{liu2025online}. We identify which local transition rows incur the extra cost of strict feasibility when the factorization is known.

Other constrained RL methods enforce constraints during policy optimization through trust-region or primal-dual updates \citep{achiam2017cpo,xu2021crpo,li2023double,ding2025npgpd}, conservative policy gradients \citep{bai2022zero,bai2023cnpgpd}, or GP-based safe exploration \citep{wachi2018safe}. Extensions address hard exploration, trajectory and action constraints, and adaptable safety specifications \citep{pankayaraj2023hilite,jiang2024penalties,lu2024coshrl,cho2024metalearning,brahmanage2025action}. Chance-constrained MDPs bound the probability that a trajectory's cumulative cost exceeds a threshold \citep{yi2025deterministic,lu2026chance}. We study a different problem: allocating transition samples before planning with expected discounted constraints.

Factored MDPs use dynamic Bayesian networks to represent large state spaces through local dynamics \citep{kearns1999efficient,boutilier2000stochastic}. Prior work exploits local structure for planning \citep{guestrin2003efficient} and obtains regret and sample-complexity bounds that scale with local rather than joint state--action counts \citep{osband2014near,chen2021factored}. \citet{chen2021factored} also study factored regret under knapsack-style constraints, rather than strict feasibility under a Slater condition. Approximate factorization yields sample bounds based on local scopes and synchronous sampling \citep{lu2025approx}, and robust factored RL uses local uncertainty sets \citep{schnitzer2026robustfactored}. Whereas \citet{seitzer2021causal} learn when actions influence parts of the state to guide exploration, we trace known dependencies under each controller to decide which dynamics need more precise estimates for a specific constraint.

\Needspace{6\baselineskip}
\paragraph{Contributions.}
\begin{itemize}
    \item \textbf{Constraint-localized learning.} We use the closed-loop cones to determine which rows need the tighter tolerance. \emph{Slater-Cone Tightened Learning} (SCTL) allocates samples at two scales and then solves a tightened empirical planning problem.
    \item \textbf{Minimax sample complexity.} Matching upper and lower bounds show that the Slater-dependent term scales with \(D_{\rm safe}\), rather than with the total number of local transition rows \(D_{\rm all}\).
    \item \textbf{Proof techniques.} We apply product-empirical Bernstein concentration to each signal's projected dynamics to obtain the sharp discount dependence. The lower bound uses separate selectors so that the hard reward and constraint rows contribute to different dimensions.
\end{itemize}

\section{Problem Setting}

We first specify the known factorization and the local policies against which we measure performance. We then define how the learner samples the unknown transition rows.

For an integer \(n\), write \([n]:=\{1,\ldots,n\}\). For a finite set \(\mathcal Y\), let \(\Delta(\mathcal Y)\) denote the probability simplex over \(\mathcal Y\). We use \(\widetilde O(\cdot)\) to suppress logarithmic factors. All values are unnormalized discounted values.

\subsection{Factored CMDP Model}
Let \(\Sset=\prod_{j=1}^{d}\Sset_j\) and \(\Aset=\prod_{h=1}^{m}\Aset_h\) be finite state and action spaces, and let \(\Xset:=\Sset\times\Aset\). A discounted CMDP with \(q\ge1\) constraints is specified by \(M=(\Sset,\Aset,P,r,c_{1:q},b_{1:q},\gamma,\rho)\). Here \(P:\Xset\to\Delta(\Sset)\) is the transition kernel, \(\gamma\in(0,1)\) is the discount factor, and \(\rho\in\Delta(\Sset)\) is the initial distribution. The one-step reward \(r\) and costs \(c_1,\ldots,c_q\) map \(\Xset\) to \([0,1]\); the budget for cost \(c_i\) is \(b_i\in[0,(1-\gamma)^{-1}]\). We call each \(f\in\{r,c_1,\ldots,c_q\}\) a \emph{signal}. Its value under policy \(\pi\), starting from \(S_0\sim\rho\), is
\[
  V_f^{M,\pi}:=\E_{M,\pi}\!\left[\sum_{t=0}^{\infty}\gamma^t f(S_t,A_t)\right].
\]
Thus \(0\le V_f^{M,\pi}\le(1-\gamma)^{-1}\). Given the policy class introduced below, the constrained objective is
\begin{equation}\label{eq:cmdp}
  \max_{\pi\in\PiSet} V_r^{M,\pi}
  \qquad
  \text{s.t.}
  \qquad
  V_{c_i}^{M,\pi}\le b_i,
  \quad i\in[q].
\end{equation}

We write \(s=(s_1,\ldots,s_d)\), \(a=(a_1,\ldots,a_m)\), and \(x=(s,a)\). For a set \(B\) of state--action coordinates, \(x[B]\) is the restriction to those coordinates and \(\Xset[B]\) is the set of possible assignments. The transition scope \(Z_j\) lists the current coordinates used to generate \(s'_j\). Then
\begin{equation}\label{eq:transition-factorization}
  P(s'\mid x)=\prod\nolimits_{j=1}^dP_j(s'_j\mid x[Z_j]),
\end{equation}
and each signal \(f\in\{r,c_1,\ldots,c_q\}\) has the additive form
\begin{equation}\label{eq:signal-factorization}
  f(x)=\sum\nolimits_{\ell\in\mathcal F_f} f_\ell(x[F_\ell]),
\end{equation}
where \(\mathcal F_f\) indexes the local terms of \(f\) and \(F_\ell\) is the scope of term \(\ell\) for that signal. All scopes are known.

The learner is given the structural specification \(\Sigma\): the state and action factors, the transition, signal, and policy scopes, the budgets, the discount factor, the initial distribution, and the policy library. The numerical transition rows \(P_j(\cdot\mid z)\) are unknown. The main theorem assumes known reward and cost functions; Appendix~\ref{app:unknown-reward-cost} treats the case where their local tables are unknown. We suppress the dependence of cones, row sets, and row counts on \(\Sigma\) when it is clear from context.

Let \(\mathcal B=\{\pi^1,\ldots,\pi^L\}\) be a known library of stationary local-product base policies. For \(\lambda\in\Delta([L])\), policy \(\pi_\lambda\) draws \(k\) with probability \(\lambda_k\) at time zero and follows \(\pi^k\) thereafter. All guarantees are relative to this class of mixtures, denoted \(\PiSet=\operatorname{conv}_0(\mathcal B)\).

\paragraph{Local-product policy scopes.}
For base policy \(\pi^k\), let \(W_h^k\subseteq[d]\) be the state scope observed by action coordinate \(a_h\). The local-product structure means that \(\pi^k(a\mid s)=\prod_{h=1}^{m}\pi_h^k(a_h\mid s[W_h^k])\). The scopes \(\{W_h^k\}_{k\in[L],h\in[m]}\) are part of the known structural specification. They are needed because a state variable can influence a future constraint either directly through a transition scope or indirectly through an action selected by the policy.

\begin{assumption}[Slater condition]
\label{ass:slater}
The learner is given a lower bound \(\zeta>0\) on the Slater margin: some policy \(\pi^{\rm sl}\in\PiSet\) satisfies \(V_{c_i}^{M,\pi^{\rm sl}}\le b_i-\zeta\) for every \(i\in[q]\). The learner need not know \(\pi^{\rm sl}\).
\end{assumption}

Nonnegative costs and the budget bound imply \(\zeta\le(1-\gamma)^{-1}\).

\subsection{Factored Generative Model}
\label{subsec:factored-generative-model}
To separate model estimation from exploration, we use a factored generative oracle. A standard generative model can sample a joint next state at a chosen state--action pair~\citep{azar2012generative}. Here the learner can instead query a local transition row directly.

Let \(\Uset=\{(j,z):j\in[d],\ z\in\Xset[Z_j]\}\) be the set of local transition rows and \(D_{\rm all}=|\Uset|\) its size. In each round the learner may choose a row \((j,z)\) based on past observations and receives a fresh draw from \(P_j(\cdot\mid z)\). Each row query counts as one primitive factor sample.

\section{Slater-Cone Tightened Learning}
\label{sec:dimensions}

In this section, we introduce Slater-Cone Tightened Learning (SCTL). Closed-loop influence cones identify which transition rows affect each signal and thus which rows need the finer sampling scale. SCTL uses the resulting bounds on reward and cost estimation error to plan with tightened empirical constraints.

\subsection{Closed-Loop Influence Cones}
\label{subsec:influence-cones}

\begin{figure}[t]
\centering
\includegraphics[width=285bp]{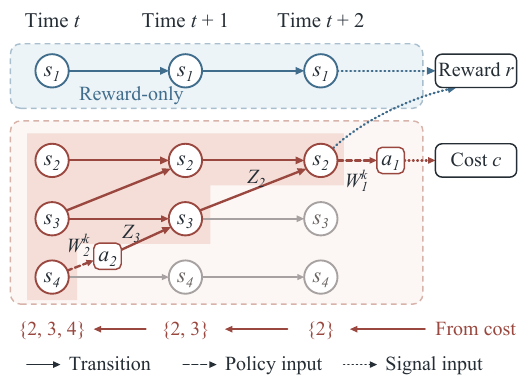}
\caption{Backward tracing from the cost at time \(t+2\) under base policy \(\pi^k\). The staircase highlights the state ancestors of that cost at each time. The reward depends on \(s_1\) and \(s_2\), so its cone contains all four factors, but only the rows of factor \(1\) are reward-only.}
\label{fig:influence-cone}
\end{figure}

SCTL traces dependencies backward from each signal through the transition laws and the policy. In Figure~\ref{fig:influence-cone}, the cost at time \(t+2\) depends only on \(a_1\), whose policy scope contains \(s_2\). One step back, the transition of \(s_2\) depends on both \(s_2\) and \(s_3\). The next step adds \(s_4\), which determines the distribution of \(a_2\) and thereby affects the transition of \(s_3\). With no other predecessors, \(K_{c,k}=\{2,3,4\}\). If the policy scope for \(a_1\) were empty, the cone for this cost would be empty.

For a signal \(f\) and base policy \(\pi^k\), the closed-loop influence cone \(K_{f,k}\subseteq[d]\) is the smallest set satisfying two conditions:
\begin{enumerate}
    \item For each scope \(F_\ell\) of \(f\), it contains its state indices and all indices in \(W_h^k\) for each action \(a_h\) in \(F_\ell\).
    \item For each \(j\in K_{f,k}\), it contains the state indices in \(Z_j\) and those in \(W_h^k\) for each action \(a_h\) appearing in \(Z_j\).
\end{enumerate}
The first condition gives the starting states; the second adds their predecessors until the set is closed. Each strict expansion adds a state coordinate, so there are at most \(d\) expansions. For the policy library, we set \(K_f=\bigcup_{k=1}^{L}K_{f,k}\). We take this union after computing the cone of each base policy because a time-zero mixture follows one base policy throughout. Taking the closure of the pooled dependencies could introduce paths that no individual policy uses.

Each \(j\in K_f\) contributes all rows of its local transition table. The resulting row set is \(\Uset_f=\{(j,z):j\in K_f,\ z\in\Xset[Z_j]\}\), which SCTL computes before sampling.

\begin{lemma}[Signal locality]
\label{lem:signal-locality}
Fix a signal \(f\), and consider two CMDPs \(M\) and \(M'\) with transition kernels \(P\) and \(P'\), respectively, and with the same reward and cost functions, initial distribution, and structural specification. If \(P_j(\cdot\mid z)=P'_j(\cdot\mid z)\) for every \((j,z)\in\Uset_f\), then
\[
\begin{aligned}
V_f^{M,\pi^k}
&=
V_f^{M',\pi^k}
\quad
\text{for every }k\in[L],
\\
V_f^{M,\pi}
&=
V_f^{M',\pi}
\quad
\text{for every }\pi\in\PiSet.
\end{aligned}
\]
\end{lemma}

\begin{proof}[Proof sketch]
Fix a base policy \(\pi^k\). The first closure condition makes the expected one-step signal under \(\pi^k\) a function only of \(s[K_{f,k}]\). The second makes \(S_t[K_{f,k}]\) a Markov process whose transition law uses only rows in \(\Uset_f\). The models agree on these rows, the reward and cost functions, and the initial distribution, so they give the same discounted value under \(\pi^k\). Linearity of the value in the time-zero mixture gives the result for \(\PiSet\).
\end{proof}

\subsection{Constraint-Relevant Dimensions and Two-Scale Sampling}
\label{subsec:two-scale-sampling}

The cones let us assign the tighter sampling target to rows that affect a constraint. The safety set contains rows in at least one constraint cone; the performance set contains the remaining reward-relevant rows:
\[
  \Uset_{\rm safe}=\bigcup\nolimits_{i=1}^{q}\Uset_{c_i},
  \qquad
  \Uset_{\rm perf}=\Uset_r\setminus\Uset_{\rm safe}.
\]
Write \(D_{\rm safe}=|\Uset_{\rm safe}|\) and \(D_{\rm perf}=|\Uset_{\rm perf}|\). Rows in the safety set are sampled to meet both value-error targets. Reward-only rows need only meet the reward target; rows in neither set are not sampled.

For the fixed \(\Sigma\) and confidence \(1-\delta\), let \(\iota\) be the Bernstein logarithmic factor defined in the appendix. Set the reward and cost precision targets to \(\tau_r=\varepsilon/8\) and \(\tau_c=\min\{\zeta/4,\varepsilon\zeta(1-\gamma)/8\}\). With a sufficiently large universal constant \(C\), the row counts are
\begin{equation}
\label{eq:explicit-row-targets}
\begin{aligned}
  n(\tau)&=\left\lceil C\iota\left(
    \frac{1}{1-\gamma}
    +\frac{1}{(1-\gamma)^2\tau}
    +\frac{1}{(1-\gamma)^3\tau^2}\right)\right\rceil,\\
  n_{\rm perf}&=n(\tau_r),\\
  n_{\rm safe}&=\max\{n(\tau_r),n(\tau_c)\}.
\end{aligned}
\end{equation}

\subsection{Tightened Empirical Planning}
\label{subsec:tightened-planning}

After sampling, SCTL forms the empirical model \(\widehat M\) from the estimated transition rows and the known reward and cost tables. When evaluating a signal, it may assign any valid probability distribution to rows outside that signal's cone, since these rows do not affect its value (Lemma~\ref{lem:signal-locality}).

For each base policy \(\pi^k\), write \(\widehat R_k=V_r^{\widehat M,\pi^k}\) and \(\widehat C_{i,k}=V_{c_i}^{\widehat M,\pi^k}\) for its empirical reward and cost values. SCTL computes uniform Bernstein radii \(B_r\) and \(B_{c_i}\) and selects a time-zero mixture by solving
\begin{equation}
\label{eq:tightened-empirical-lp}
    \max_{\lambda\in\Delta([L])}
\sum_{k=1}^{L}\lambda_k\widehat R_k,\ 
s.t. \sum_{k=1}^{L}\lambda_k\widehat C_{i,k}
\le
b_i-B_{c_i},
 i\in[q].
\end{equation}

The radius \(B_{c_i}\) bounds the error in the estimated value of cost \(c_i\) on the confidence event. On that event, every policy satisfying the tightened empirical constraints is feasible in the true CMDP. Once the base policies have been evaluated in the empirical model, this is a linear program over \(L\) mixture weights with \(q\) budget constraints. Algorithm~\ref{alg:safety-dim} summarizes the procedure.

\begin{algorithm}[!htbp]
\caption{Slater-Cone Tightened Learning (SCTL)}
\label{alg:safety-dim}\label{alg:safety-dimension}\label{alg:minimax}\label{alg:constraint-aware}\label{alg:sctl-revised}
\begin{algorithmic}[1]
\Require Structural specification \(\Sigma\), parameters \((\varepsilon,\delta,\zeta)\), and access to empirical values of the base policies.
\State Compute the cone \(K_f\) for each signal and form the row sets \(\Uset_{\rm perf}\) and \(\Uset_{\rm safe}\).
\State Query each row in \(\Uset_{\rm perf}\) for \(n_{\rm perf}\) draws and each row in \(\Uset_{\rm safe}\) for \(n_{\rm safe}\) draws, using \eqref{eq:explicit-row-targets}.
\State Estimate the active rows and assign valid probability distributions to unsampled rows. Compute the Bernstein radii \(B_r\) and \(B_{c_i}\).
\State Evaluate \(\widehat R_k\) and \(\widehat C_{i,k}\) for each base policy, and solve the tightened LP \eqref{eq:tightened-empirical-lp} for \(\widehat\lambda\).
\Ensure The mixture vector \(\widehat\lambda\) and the time-zero mixture policy \(\widehat\pi:=\pi_{\widehat\lambda}\).
\end{algorithmic}
\end{algorithm}

\section{Theoretical Guarantees}
\label{sec:theory}

In this section, we establish the dimension-wise minimax sample complexity of strictly feasible learning. We first bound the samples SCTL needs for a fixed specification, then construct a hard family that matches this rate in the worst case and discuss when localization reduces the sample count.

For a true model \(M\), let \(\pi_M^\star\) maximize reward over policies in \(\PiSet\) that satisfy the original constraints.

\subsection{Sample-Complexity Upper Bound}
\label{subsec:upper-bound}

The upper bound has two steps: control each signal's value-estimation error on its projected dynamics, then use those error bounds to analyze the tightened empirical LP. Write \(n_u\) for the count of row \(u\), and set \(n_f=\min_{u\in\Uset_f}n_u\) when \(\Uset_f\neq\varnothing\).

\begin{proposition}[Uniform Bernstein value-error bound]
\label{prop:signal-bernstein}
Suppose the row counts are fixed before sampling. There exists a universal constant \(C>0\) such that, if \(n_f\ge 16(1-\gamma)^{-1}\iota\) for every signal with nonempty active support, then with probability at least \(1-\delta\), simultaneously for every \(f\in\{r,c_1,\ldots,c_q\}\) and every \(\pi\in\PiSet\),
\[
\left|
V_f^{M,\pi}-V_f^{\widehat M,\pi}
\right|
\!\le
\!C
\sqrt{\frac{\iota}
{(1-\gamma)^3n_f}}
\!+\!
C\frac{\iota}
{(1-\gamma)^2n_f}.
\]
If \(\Uset_f=\varnothing\), the value-estimation error is zero. The bound depends only on rows in \(\Uset_f\) and remains valid when \(\pi\) is selected after observing the empirical model.
\end{proposition}
The proof of Proposition~\ref{prop:signal-bernstein} (Appendix~\ref{app:bernstein-transfer}) applies product-empirical Bernstein concentration to the projected dynamics. The resulting event holds uniformly over signals, projected configurations, recursion levels, and base policies, so it also covers the mixture selected by empirical planning. The higher-order Bernstein recursion gives the sharp \((1-\gamma)^{-3}\) dependence in the sample count.

\begin{theorem}[Fixed-specification sample-complexity upper bound]
\label{thm:fixed-upper}
Fix \(\gamma\in[1/2,1)\), \(0<\varepsilon\le(1-\gamma)^{-1}\), \(\delta\in(0,1/3)\), and a structural specification \(\Sigma\) with a finite library \(\mathcal B\) of local-product policies. Suppose Assumption~\ref{ass:slater} holds, the reward and cost functions are known, and the learner has access to the factored generative oracle and exact empirical values of the base policies. With probability at least \(1-\delta\), Algorithm~\ref{alg:safety-dim} with the row counts in \eqref{eq:explicit-row-targets} returns a policy \(\widehat\pi\in\PiSet=\operatorname{conv}_0(\mathcal B)\) that is feasible in the true CMDP and \(\varepsilon\)-optimal among feasible policies in \(\PiSet\), i.e., \(V_r^{M,\widehat\pi}\ge V_r^{M,\pi_M^\star}-\varepsilon\). Its total primitive factor-sample complexity \(N\) satisfies
\[
N
\le
\widetilde O\!\left(
\frac{D_{\rm perf}}
{(1-\gamma)^3\varepsilon^2}
+
\frac{D_{\rm safe}}
{(1-\gamma)^5\varepsilon^2\zeta^2}
\right),
\]
where the logarithmic factors depend on \(L\), \(q\), the projected cone sizes, \((1-\gamma)^{-1}\), and \(\delta^{-1}\).
\end{theorem}
The proof in Appendix~\ref{app:upper-assembly} uses different error tolerances for reward and cost. On the event in Proposition~\ref{prop:signal-bernstein}, let \(B_r\) bound the reward-value error uniformly over \(\PiSet\), and let \(B_c:=\max_i B_{c_i}\) bound the cost-value errors. Tightening ensures feasibility in the true model on this event. To bound the reward loss, give a Slater policy weight \(2B_c/\zeta\) and give the remaining weight to \(\pi_M^\star\). When \(B_c\le\zeta/4\), this mixture satisfies the tightened empirical constraints. Comparing its reward with that of the empirical optimizer gives
\begin{equation}
\label{eq:slater-reward-comparison}
V_r^{M,\pi_M^\star}
-
V_r^{M,\widehat\pi}
\le
2B_r
+
\frac{2B_c}{\zeta(1-\gamma)}.
\end{equation}
It is therefore sufficient to take \(B_r=O(\varepsilon)\) and \(B_c=O(\varepsilon\zeta(1-\gamma))\). Substituting these two targets into Proposition~\ref{prop:signal-bernstein} yields \(n_{\rm perf}=\widetilde O((1-\gamma)^{-3}\varepsilon^{-2})\) and \(n_{\rm safe}=\widetilde O((1-\gamma)^{-5}\varepsilon^{-2}\zeta^{-2})\). Hence only constraint-relevant rows incur the additional \((1-\gamma)^{-2}\zeta^{-2}\) cost required by strict feasibility.

\paragraph{Comparison with prior rates.}
The performance term has the sharp \((1-\gamma)^{-3}\varepsilon^{-2}\) dependence of discounted MDP learning \citep{azar2012generative,sidford2018near}. Table~\ref{tab:rate_comparison} separates two ways to reduce the dimension factor in the strict-feasibility bound. The tabular bound charges the Slater-sensitive scale to all \(SA\) state--action pairs \citep{vaswani2022cmdp}. Factoring the model replaces \(SA\) by the local row count \(D_{\rm all}\), but a uniform safety target still charges every local row at that scale. Theorem~\ref{thm:fixed-upper} reserves this precision for the \(D_{\rm safe}\) rows in the constraint cones. Reward-only rows remain at the ordinary performance scale.

\begin{table}[!htbp]
\centering
\caption{Transition sample complexity up to logarithmic factors. Multiply each entry by its column scale and add. The first and last rows give minimax rates in their respective regimes; the middle row is an upper bound. The tabular rate counts joint transition queries; the factored rates count primitive factor samples.}
\label{tab:rate_comparison}
\small
\begin{tabular}{@{}lcc@{}}
\toprule
Setting &
\shortstack{Performance scale\\ \((1-\gamma)^{-3}\varepsilon^{-2}\)} &
\shortstack{Safety scale\\ \((1-\gamma)^{-5}\varepsilon^{-2}\zeta^{-2}\)} \\
\midrule
Tabular strict CMDP & -- & \(SA\) \\
All-transition factored & -- & \(D_{\rm all}\) \\
This work & \(D_{\rm perf}\) & \(D_{\rm safe}\) \\
\bottomrule
\end{tabular}
\end{table}

\Needspace{9\baselineskip}
\begin{remark}[Approximate policy evaluation]
\label{rem:approximate-branch-evaluation}
The learner can also use approximate empirical values of the base policies. Suppose a numerical evaluator approximates their empirical reward values within \(\eta_r\) and their empirical cost values within \(\eta_c\), with \(B_c+\eta_c\le\zeta/4\). SCTL may then solve the empirical linear program using the approximate values and constraints tightened by \(B_{c_i}+\eta_c\). The returned policy remains feasible in the true CMDP, and
\[
V_r^{M,\pi_M^\star}
-
V_r^{M,\widetilde\pi}
\le
2(B_r+\eta_r)
+
\frac{2(B_c+\eta_c)}
{\zeta(1-\gamma)}.
\]
Thus the conclusion of Theorem~\ref{thm:fixed-upper} is preserved when \(\eta_r=O(\varepsilon)\) and \(\eta_c=O(\varepsilon\zeta(1-\gamma))\) with sufficiently small constants.
\end{remark}

\begin{corollary}[Conservative cone specification]
\label{cor:conservative-cones}
Let \(\widetilde{\Uset}_{\rm safe}\supseteq\Uset_{\rm safe}\) and \(\widetilde{\Uset}_{r}\supseteq\Uset_r\), and define \(\widetilde{\Uset}_{\rm perf}:=\widetilde{\Uset}_{r}\setminus\widetilde{\Uset}_{\rm safe}\). If SCTL samples rows in \(\widetilde{\Uset}_{\rm safe}\) at the safety target and rows in \(\widetilde{\Uset}_{\rm perf}\) at the performance target, then the feasibility and optimality conclusions of Theorem~\ref{thm:fixed-upper} remain valid, with sample complexity
\[
\widetilde O\!\left(
\frac{|\widetilde{\Uset}_{\rm perf}|}
{(1-\gamma)^3\varepsilon^2}
+
\frac{|\widetilde{\Uset}_{\rm safe}|}
{(1-\gamma)^5\varepsilon^2\zeta^2}
\right).
\]
\end{corollary}

\begin{proof}
Every truly constraint-relevant row is still sampled at the safety precision, and every reward-relevant row is sampled at least at the performance precision. The value-error bounds used in Theorem~\ref{thm:fixed-upper} therefore remain valid. Conservative cone overestimation affects only the sample count; omitting a truly constraint-relevant row, by contrast, provides no general feasibility certificate.
\end{proof}

\subsection{Matching Minimax Lower Bound}
\label{subsec:lower-bound}

The upper bound leaves open whether a different allocation could improve either dimension term. We construct a family with a single aggregate constraint in which even an adaptive learner must spend samples at the reward scale on one set of rows and at the Slater-sensitive scale on another.

\begin{theorem}[Dimension-wise minimax sample-complexity lower bound]
\label{thm:dimension-lower}
For some universal constants \(c,c_0,D_0>0\), let \(D_{\rm perf}\) and \(D_{\rm safe}\) be integers, each zero or at least \(D_0\), and take \(\gamma\in[1/2,1)\), \(0<\varepsilon\le c_0\), and \(0<\zeta\le c_0(1-\gamma)^{-1}\). There is a polynomial-size specification \(\Sigma_D\) with unknown transition rows, constant transition-scope width, and one constraint. For \(x\in\{\mathrm{perf},\mathrm{safe}\}\), its dimension \(D_x(\Sigma_D)\) is \(\Theta(D_x)\) if \(D_x>0\) and zero otherwise. Let \(\mathfrak M(\Sigma_D,\zeta)\) be the CMDPs with that specification and Slater margin at least \(\zeta\) in \(\PiSet\). Suppose a possibly randomized and adaptive learner uses at most \(N\) primitive samples almost surely and, on every model in this family, returns a policy in \(\PiSet\) that is feasible in the true CMDP and \(\varepsilon\)-optimal among feasible policies in \(\PiSet\) with probability at least \(2/3\). Then
\[
N
\ge
c\left(
\frac{D_{\rm perf}}
{(1-\gamma)^3\varepsilon^2}
+
\frac{D_{\rm safe}}
{(1-\gamma)^5\varepsilon^2\zeta^2}
\right).
\]
\end{theorem}
The construction in Appendix~\ref{app:lower} uses two sets of chains. Each chain starts in a waiting state with a small probability of moving to an absorbing state. In a reward chain, changing this probability changes which policy earns the most reward. In a constraint chain, it determines whether a high-reward policy meets the budget. A common Slater policy makes it possible to repair an infeasible mixture, but the repair loses reward. As a result, the learner must distinguish smaller changes in the constraint chains than in the reward chains.

Separate selector coordinates route policies to the reward and constraint chains. A shared unknown selector would belong to both cones, preventing the construction from keeping the two row counts independent. With separate selectors, a row-wise change of measure adds the samples needed to test each transition alternative, even with a single aggregate constraint.

\subsection{Minimax Interpretation and Extensions}
\label{subsec:minimax-interpretation}

To see when localized sampling improves on learning every row at the safety scale, consider \(d\) dynamically independent subsystems with constant-size local transition tables and policies whose local neighborhoods do not cross subsystem boundaries. If the reward depends on all \(d\) subsystems while the constraint depends only on subsystem \(1\), then \(D_{\rm perf}=\Theta(d)\) and \(D_{\rm safe}=\Theta(1)\). The localized and all-transition strict complexities are, respectively,
\[
\begin{aligned}
&\widetilde O\!\left(
\frac{d}{(1-\gamma)^3\varepsilon^2}
+
\frac{1}{(1-\gamma)^5\varepsilon^2\zeta^2}
\right),
\\
&\widetilde O\!\left(
\frac{d}{(1-\gamma)^5\varepsilon^2\zeta^2}
\right).
\end{aligned}
\]
Only the constrained subsystem incurs the Slater-dependent sample cost. More generally, the relative saving is largest when safety rows form a small fraction of the model and the safety target is much tighter than the reward target, as with a small Slater margin. A large factored model does not by itself imply a gain: if every subsystem can influence the constraint, then \(D_{\rm safe}=\Theta(d)\).

The \hyperref[app:technical]{technical appendix} gives the complete proofs and discusses unknown reward and cost factors, nonuniform allocations, synchronized simulator queries, and larger policy classes.

\FloatBarrier
\section{Experiments}
\label{sec:experiments}

The storage-control and queue-network experiments compare sampling allocations when only a subset of factors enters the cost. The discounted product CMDP compares the factored schedules with an adapted tabular baseline. Appendix~\ref{app:experiments} gives the experimental protocols, cone-size ablations, and graph-search timings.

\begin{figure}[!htbp]
\centering
\includegraphics[width=\textwidth]{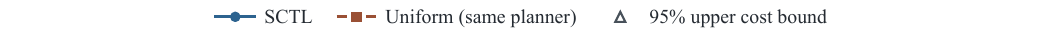}\par
\begin{subfigure}[b]{0.485\textwidth}
  \centering
  \includegraphics[width=\linewidth]{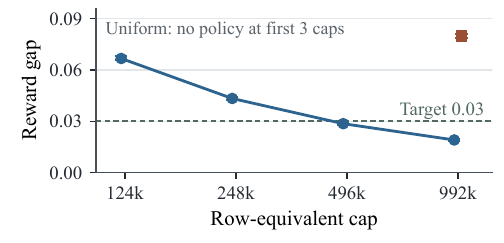}
  \caption{Reward gap}
  \label{fig:ieee-budget-gap}
\end{subfigure}\hfill
\begin{subfigure}[b]{0.485\textwidth}
  \centering
  \includegraphics[width=\linewidth]{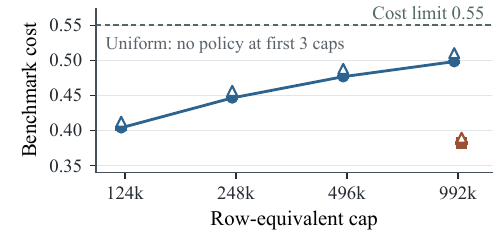}
  \caption{Benchmark cost and audit}
  \label{fig:ieee-budget-cost}
\end{subfigure}
\caption{IEEE-14 with a shared planner (50 seeds per cap). Reward gaps are relative to the best feasible mixture. Open triangles show the largest simultaneous 95\% cost upper bound. Lines show medians, with min--max whiskers over returned policies. Uniform sampling returns no policy at the first three caps. Markers at a common cap are slightly offset.}
\label{fig:ieee-joint}
\end{figure}

\paragraph{IEEE-14 storage control.} We place storage at bus 14 of the IEEE-14 test network and use DC power-flow sensitivities to measure loading pressure on lines 9--14 and 13--14. The reward uses all 80 remote factors, while the cost uses local load, local price, and five remote factors. This gives a safety-row fraction of \(D_{\rm safe}/D_{\rm all}=7/82\). We draw samples from one representative row per factor and report \emph{row-equivalent budgets} by charging its sample count to each of the factor's four rows without query reuse.

SCTL and uniform sampling use the same budget caps and the same tightened LP over mixtures of 289 threshold policies. Both methods set the tightening margin using the sample counts of the cost-relevant factors. For SCTL we set \(\zeta=0.1\) and \(N_{\rm safe}=\lceil N_{\rm perf}/\zeta^2\rceil\). Reward and cost are functions of the factor means, which we evaluate using the true distributions. A run succeeds jointly if it returns a policy with cost at most \(0.55\) and reward within \(0.03\) of the best feasible mixture. We also check feasibility with an independent one-sided cost bound.

At 496{,}000 row-equivalent samples, SCTL meets both targets in all 50 runs; uniform sampling returns no policy (Figure~\ref{fig:ieee-joint}). The largest SCTL reward gap is \(0.0292\), and the largest simultaneous 95\% upper cost bound is \(0.4879\). The pointwise 95\% Wilson intervals for joint success at that cap are \([0.929,1]\) for SCTL and \([0,0.071]\) for uniform sampling. At 124{,}000, SCTL meets the cost budget in every run but misses the reward target. At 992{,}000, uniform sampling returns a feasible policy in every run, but none reaches the reward target. In the cone ablation, SCTL and all-transition strict use the same number of samples once the constraint includes all factors (Appendix~\ref{app:ieee14-storage}).

\begin{figure}[!htbp]
\centering
\includegraphics[width=0.66\linewidth]{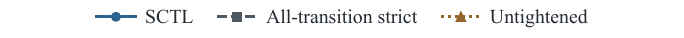}\hfill
\includegraphics[width=0.323\linewidth]{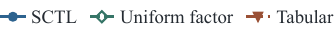}\par
\begin{subfigure}[b]{0.323\textwidth}
  \centering
  \includegraphics[width=\linewidth]{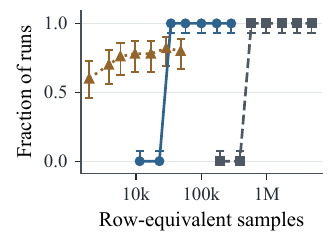}
  \caption{Queue: feasible output}
  \label{fig:queue-budget-feasible}
\end{subfigure}\hfill
\begin{subfigure}[b]{0.323\textwidth}
  \centering
  \includegraphics[width=\linewidth]{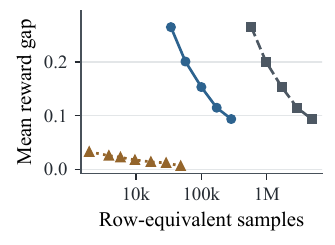}
  \caption{Queue: reward gap}
  \label{fig:queue-budget-gap}
\end{subfigure}\hfill
\begin{subfigure}[b]{0.323\textwidth}
  \centering
  \includegraphics[width=\linewidth]{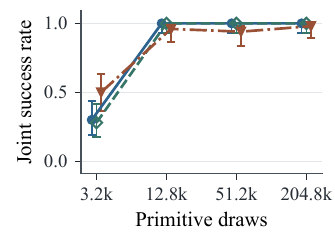}
  \caption{Product CMDP: joint success}
  \label{fig:product-budget-joint}
\end{subfigure}
\caption{Budget sweeps with 50 seeds per setting. Feasible-output rates use all runs. Queue reward gaps average over returned policies, including infeasible outputs, and are shown only at budgets with at least one output. The discounted product CMDP uses reward accuracy \(0.20\); its tabular baseline is adapted from \citet{vaswani2022cmdp}. SCTL and uniform factor sampling tie at its three largest budgets, with markers offset to show both. Rate intervals are pointwise 95\% Wilson intervals.}
\label{fig:additional-budget-sweeps}
\end{figure}

\paragraph{Queue-network control.} With 120 remote queues and one bottleneck, the safety-row fraction is \((1+k)/121\) when \(k\) remote queues enter the cost. For \(k=5\), the first tested budgets at which all 50 runs return feasible policies are 34{,}320 row-equivalent samples for SCTL and 580{,}800 for all-transition strict (Figure~\ref{fig:additional-budget-sweeps}(\subref{fig:queue-budget-feasible}--\subref{fig:queue-budget-gap})). The paired runs use the same estimates for planning, but charge different numbers of rows at the safety precision. Untightened planning returns policies at lower budgets, some of which violate the cost limit.

\paragraph{Discounted CMDP comparison.} In the two-factor CMDP, half the rows are safety rows. We use the same policy library and tightening rule for SCTL, uniform factor sampling, and the adapted tabular baseline. Each joint transition sample costs two primitive draws. At 3{,}200 draws, the tabular baseline has more joint successes than SCTL (\(25/50\) versus \(15/50\)) but returns two infeasible policies, compared with none for SCTL. At 12{,}800 draws both factored methods meet both targets in all 50 runs (Figure~\ref{fig:additional-budget-sweeps}(\subref{fig:product-budget-joint})). Changing the allocation offers no consistent advantage over uniform factor sampling in this example, where there are as many safety rows as reward-only rows.

On a bidirectional chain of \(10^4\) factors, building the graph and finding the full predecessor set took a median of \(6.5\) ms, excluding policy evaluation and planning (Appendix~\ref{app:cone-search}).

\section{Discussion}

While factorization can reduce the number of transition rows to learn, the closed-loop constraint cones determine which rows need the tighter Slater-sensitive precision. If the cones cover the whole model, SCTL reduces to the all-transition strict rate. The matching lower bound shows that the dependence on the safety-row count cannot in general be improved within this setting.

Our guarantee compares with the best feasible mixture in \(\PiSet\). Let \(V_{\rm all}^\star(M)\) and \(V_\Pi^\star(M)\) denote the best feasible reward over all stationary Markov policies and over \(\PiSet\), respectively. Relative to the former, Theorem~\ref{thm:fixed-upper} gives \(V_{\rm all}^\star(M)-V_r^{M,\widehat\pi}\le \Delta_{\rm arch}(M)+\varepsilon\), where \(\Delta_{\rm arch}(M)=V_{\rm all}^\star(M)-V_\Pi^\star(M)\) is the cost of restricting the policy class.

The analysis assumes known scopes, factored generative access, a lower bound on the Slater margin, and access to empirical values of the base policies. Under approximate factorization, missing a dependency can invalidate the feasibility guarantee, so extending the result would require one-sided control of the resulting cost-value error. Online sampling and planning over richer policy classes raise separate questions about obtaining the necessary samples and evaluating candidate policies.

\FloatBarrier
\bibliographystyle{aaai2027}
\bibliography{references}

\clearpage
\appendix
\counterwithin{lemma}{section}
\counterwithin{proposition}{section}
\counterwithin{theorem}{section}
\counterwithin{corollary}{section}
\counterwithin{equation}{section}
\counterwithin{figure}{section}
\counterwithin{table}{section}
\allowdisplaybreaks

\newcommand{\KL}{\mathrm{KL}}
\newcommand{\Ber}{\operatorname{Ber}}

\section*{Technical Appendix}
\label{app:technical}
\addcontentsline{toc}{section}{Technical Appendix}

Sections~\ref{app:upper} and \ref{app:lower} prove the upper and lower sample-complexity bounds, respectively. Section~\ref{app:extensions} treats unknown scalar signals, synchronous sampling, nonuniform allocations, and larger policy classes. Section~\ref{app:experiments} gives the IEEE-14 protocol and the additional experiments.

\section{Proof of Theorem~\ref{thm:fixed-upper} (Upper Bound)}
\label{app:upper}

\subsection{Setting and Projected Dynamics}

The main theorem uses known reward and cost tables, unknown transition rows, and a predetermined sample count for each queried row. Each oracle call is fresh conditional on the chosen row and the past. Thus under SCTL's deterministic schedule, the samples within each row and across distinct rows are independent. All signals take values in \([0,1]\); a Slater policy in \(\PiSet\) has cost at most \(b_i-\zeta\) for every \(i\).

In proofs, \(V_f^{M,\pi}(s)\) is the value conditional on \(S_0=s\), and \(V_f^{M,\pi}(\rho)=\E_{S_0\sim\rho}V_f^{M,\pi}(S_0)\) is the scalar denoted \(V_f^{M,\pi}\) in the main paper. When used as a function or in a sup norm below, \(V_f^{M,\pi}\) is the state-indexed value. Its range is contained in \([0,(1-\gamma)^{-1}]\). For time-zero mixtures, conditioning on the selected base policy gives \(V_f^{M,\pi_\lambda}(s)=\sum_k\lambda_k V_f^{M,\pi^k}(s)\), and the same identity holds after averaging over \(\rho\) and in the empirical model.

\paragraph{Computing a cone for each base policy.}
Fix a signal \(f\) and a base policy \(\pi^k\). For a state--action scope \(B\), write \(\mathsf{st}(B)\) and \(\mathsf{ac}(B)\) for its state and action indices. Replacing each action in \(B\) by the states it observes under \(\pi^k\) gives \(G_k(B)=\mathsf{st}(B)\cup\bigcup_{h\in\mathsf{ac}(B)}W_h^k\). Compute the cone by
\begin{equation}\label{app:eq:auto-063}
\begin{aligned}
K_{f,k}^{(0)}&=\bigcup_{\ell\in\mathcal F_f}G_k(F_\ell),\\
K_{f,k}^{(t+1)}&=K_{f,k}^{(t)}\cup\bigcup_{j\in K_{f,k}^{(t)}}G_k(Z_j),\\
K_{f,k}&=K_{f,k}^{(d)}.
\end{aligned}
\end{equation}
Each strict expansion adds a state index, so \(K_{f,k}^{(d)}\) is a fixed point. Any set that satisfies the two conditions in the main-text definition contains \(K_{f,k}^{(0)}\) and, by induction, every expansion. Thus the fixed point is the smallest such set.

Write \(\Uset_{f,k}=\{(j,z):j\in K_{f,k},\ z\in\Xset[Z_j]\}\) and \(\Uset_f=\bigcup_{k=1}^L\Uset_{f,k}\). Let \(\Xset_{f,k}\) denote the assignments to the state coordinates in \(K_{f,k}\) and the action coordinates appearing in any \(F_\ell\) of \(f\) or \(Z_j\) for \(j\in K_{f,k}\). Let \(N_{\rm proj}=\max_{f,k}|\Xset_{f,k}|\). We count all assignments in this definition, even when a base policy uses only some of the actions.

\begin{lemma}[Predecessor closure and projected dynamics]\label{app:lem-cone-projection-bernstein}
Under base policy \(\pi^k\), the next-state law on \(K_{f,k}\) and the conditional mean of \(f\) depend only on \(s[K_{f,k}]\). The projected transition law uses only rows in \(\Uset_{f,k}\). These statements also hold in the empirical model.
\end{lemma}
\begin{proof}
By \eqref{app:eq:auto-063}, \(G_k(Z_j)\subseteq K_{f,k}\) for each \(j\in K_{f,k}\). Conditional on \(s,a\), the projected next-state law is the product of the \(j\)-factors over this cone. All of their state inputs, and the state inputs to the policy for the relevant actions, are in \(K_{f,k}\). Integrating the product over those actions gives the claimed law. The starting set contains \(G_k(F_\ell)\) for every local signal term, so the same argument gives the conditional mean of \(f\). This uses only the scopes, which are unchanged in the empirical model. Consequently, Bellman resolvents and conditional variances of projected functions remain projected.
\end{proof}

To obtain Lemma~\ref{lem:signal-locality} of the main paper, apply this projection to any two models agreeing on \(\Uset_f\). For each base policy they agree on the projected law, the conditional mean of the signal, and the projected initial distribution. They therefore agree on the value of the base policy, and the result extends to time-zero mixtures by linearity.

\subsection{Bernstein Value-Error Bounds}
\label{app:bernstein-transfer}

We combine a one-step concentration bound for products of empirical rows with the discounted variance argument used in tabular generative-model analyses \citep{azar2012generative,sidford2018near}.

\begin{lemma}[Product-empirical Bernstein with exact factors]\label{app:lem-product-bernstein}\label{lem:product-bernstein-known}
Let \(J=J_{\rm unk}\dot\cup J_{\rm known}\), and let \(p=(\otimes_{j\in J_{\rm unk}}p_j)\otimes(\otimes_{j\in J_{\rm known}}p_j)\). For \(j\in J_{\rm unk}\), let \(Y_{j,1},\ldots,Y_{j,n_j}\) be iid from \(p_j\), mutually independent across unknown factors, and let \(\widehat p_j\) be the empirical law. For \(j\in J_{\rm known}\), set \(\widehat p_j=p_j\) exactly. Put \(\widehat p=\bigotimes_{j\in J}\widehat p_j\) and \(n=\min_{j\in J_{\rm unk}}n_j\). If \(J_{\rm unk}=\emptyset\), then \((\widehat p-p)v=0\). Otherwise, for every fixed function \(v\) whose range length is at most \(R\) and every \(t>0\),
\begin{equation}\label{app:eq:auto-064}
 \Pr\!\left(
 |(\widehat p-p)v|>
 \sqrt{\frac{2\operatorname{Var}_p(v)t}{n}}
 +\frac{2Rt}{3n}
 \right)\le2e^{-t}.
\end{equation}
The bound has no multiplicative dependence on the number of product factors or on their output alphabet sizes.
\end{lemma}
\begin{proof}
If \(J_{\rm unk}=\emptyset\), every factor is inserted exactly and the error is zero. Otherwise, average over the known coordinates and define \(\bar v(y_{J_{\rm unk}})=\E[v(y_{J_{\rm unk}},Y_{J_{\rm known}})]\), where \(Y_{J_{\rm known}}\sim\otimes_{j\in J_{\rm known}}p_j\). Then \((\widehat p-p)v=(\widehat p_{\rm unk}-p_{\rm unk})\bar v\), the range of \(\bar v\) is at most \(R\), and \(\operatorname{Var}_{p_{\rm unk}}(\bar v)\le\operatorname{Var}_{p}(v)\) by the conditional-variance decomposition. Thus it suffices to prove the all-unknown case on \(J_{\rm unk}\).

First suppose \(n_j=n\) for all unknown \(j\). Conditional on all samples, draw independent uniform permutations of \([n]\) for all but one unknown factor. Multilinearity gives
\begin{equation}\label{app:eq:auto-065}
 \begin{aligned}
 \widehat p_{\rm unk}\bar v
 &=
 \E_\sigma\!\left[
   \frac1n\sum_{i=1}^n
   \bar v(Y_{j_1,i},Y_{j_2,\sigma_2(i)},\ldots,Y_{j_m,\sigma_m(i)})
 \right.\\
 &\hspace{7.5em}\left.
   \middle|\,(Y_{j,k})_{j\in J_{\rm unk},k}
 \right].
 \end{aligned}
\end{equation}
For fixed permutations, the \(n\) vectors inside the average are iid from \(p_{\rm unk}\). Conditional Jensen's inequality followed by the ordinary Bernstein mgf bound yields, for each admissible \(\lambda>0\),
\begin{equation}\label{app:eq:auto-066}
 \E e^{\lambda(\widehat p-p)v}
 \le
 \exp\!\left(
 \frac{\lambda^2\operatorname{Var}_{p_{\rm unk}}(\bar v)}
      {2n\{1-\lambda R/(3n)\}}
 \right).
\end{equation}
Since \(\operatorname{Var}_{p_{\rm unk}}(\bar v)\le\operatorname{Var}_p(v)\), Chernoff's method gives the upper tail, and applying the same argument to \(-v\) gives the lower tail. For unequal sample sizes, independently choose a uniformly random subset of size \(n\) from each unknown factor's sample pool. The product of the full empirical laws is the conditional expectation of the product of these subset empirical laws, so a second conditional-Jensen step reduces the claim to the equal-size case.
\end{proof}

\begin{lemma}[Policy-induced one-step Bernstein condition]\label{app:lem-policy-one-step-bernstein}
Fix \(f,k\), let \(K,\widehat K\) be the true and empirical projected kernels under \(\pi^k\), and let \(v\ge0\) be a deterministic function of the projected state. Suppose that each row in \(\Uset_{f,k}\) has at least \(n_f>0\) samples. For any \(\iota>0\), with probability at least \(1-2|\Xset_{f,k}|e^{-\iota}\), at every projected state,
\begin{equation}\label{app:eq:auto-067}
 |(\widehat K-K)v|
 \le
 \sqrt{\frac{2\iota}{n_f}}\sqrt{\operatorname{Var}_{K}(v)}
 +
 \frac{2\iota}{3n_f}\|v\|_\infty\one.
\end{equation}
\end{lemma}
\begin{proof}
Apply Lemma~\ref{app:lem-product-bernstein} to the product of rows used at each assignment in \(\Xset_{f,k}\), with \(t=\iota\) and range at most \(\|v\|_\infty\). Use a union bound over assignments. At a projected state, average over actions under the base policy. Jensen's inequality bounds the average of the conditional standard deviations by the square root of the average conditional variance, and total variance bounds the latter variance by \(\operatorname{Var}_K(v)\).
\end{proof}

\begin{lemma}[Discounted total-standard-deviation bound]\label{app:lem-discounted-std}
Let \(K\) be a stochastic kernel and let \(v=(I-\gamma K)^{-1}g\) for some \(g\ge0\). Then
\begin{equation}\label{app:eq:auto-068}
 \left\|(I-\gamma K)^{-1}
 \sqrt{\operatorname{Var}_K(v)}\right\|_\infty
 \le
 \frac{\sqrt2}{\gamma}\sqrt{(1-\gamma)^{-1}}\,\|v\|_\infty .
\end{equation}
\end{lemma}
\begin{proof}
Let \(R=(I-\gamma K)^{-1}\) and \(w=\operatorname{Var}_K(v)\). Since \(Kv=(v-g)/\gamma\),
\(w=Kv^2-\gamma^{-2}(v-g)^2 \le \gamma^{-2}\{(\gamma^2K-I)v^2+2vg\}\).
Because \(\gamma^2K-I=-(I-\gamma K)-\gamma(1-\gamma)K\), positivity of \(R\) gives \(R(\gamma^2K-I)v^2=-v^2-\gamma(1-\gamma)RKv^2\le0\). Consequently,
\begin{equation}\label{app:eq:auto-069}
\begin{aligned}
 Rw
 &\le
 2\gamma^{-2}R(vg)
 \le
 2\gamma^{-2}\|v\|_\infty Rg
 =
 2\gamma^{-2}\|v\|_\infty v
 \\
 &\le
 2\gamma^{-2}\|v\|_\infty^2\one.
\end{aligned}
\end{equation}
Each row of \((1-\gamma)R\) is a probability distribution. Jensen's inequality gives \(R\sqrt w=(1-\gamma)^{-1}\{(1-\gamma)R\sqrt w\}\le \sqrt{(1-\gamma)^{-1} Rw}\), which proves the display.
\end{proof}

\begin{lemma}[Higher-order Bernstein recursion]\label{app:lem-bernstein-recursion}
Let \(g_0=f^\pi\), \(v_\ell=(I-\gamma K)^{-1}g_\ell\), \(g_{\ell+1}=\sqrt{\operatorname{Var}_K(v_\ell)}\), and \(\widehat v_\ell=(I-\gamma\widehat K)^{-1}g_\ell\). If \(|(\widehat K-K)v_\ell|\le a g_{\ell+1}+b\|v_\ell\|_\infty\one\) for \(0\le\ell\le m\), \(V_{\ell+1}\le C_{\rm std}V_\ell\) with \(V_\ell=\|v_\ell\|_\infty\) and \(C_{\rm std}=\sqrt2\,\gamma^{-1}\sqrt{(1-\gamma)^{-1}}\), \(A:=\gamma aC_{\rm std}\le1/2\), \(B:=\gamma b(1-\gamma)^{-1}\), and \(m=1+\lceil\log_2((1-\gamma)^{-1})\rceil\), then
\begin{equation}\label{app:eq:auto-070}
\begin{aligned}
  \|\widehat v_0-v_0\|_\infty&\le C(1-\gamma)^{-1}(A+B),\\
  \|\widehat v_0-v_0\|_\infty
  &\le C\left(\sqrt{\frac{\iota}{(1-\gamma)^3n}}+\frac{\iota}{(1-\gamma)^2n}\right)\\
  &\hspace{2em}\text{when }a=\sqrt{2\iota/n},\ b=2\iota/(3n).
\end{aligned}
\end{equation}
\end{lemma}

\begin{proof}
Let \(E_\ell=\|\widehat v_\ell-v_\ell\|_\infty\) and \(\widehat R=(I-\gamma\widehat K)^{-1}\). The resolvent identity gives \(\widehat v_\ell-v_\ell=\gamma\widehat R(\widehat K-K)v_\ell\). Positivity and \(\widehat R\one=(1-\gamma)^{-1}\one\) imply
\begin{equation}\label{app:eq:bernstein-error-step}
 E_\ell\le \gamma a(E_{\ell+1}+V_{\ell+1})
     +\gamma b(1-\gamma)^{-1}V_\ell.
\end{equation}
Indeed, \(\widehat R g_{\ell+1}=\widehat v_{\ell+1}\). If \(V_\ell=0\), then \(g_\ell=0\) and \(E_\ell=0\). Put \(r_\ell=E_\ell/V_\ell\) for \(V_\ell>0\) and zero otherwise. Dividing \eqref{app:eq:bernstein-error-step} gives \(r_\ell\le A(r_{\ell+1}+1)+B\). Hence \(r_0\le A^m r_m+(A+B)\sum_{j=0}^{m-1} A^j\). Since \(g_m\ge0\), we have \(V_m\ge\|g_m\|_\infty\) and \(E_m\le 2(1-\gamma)^{-1}\|g_m\|_\infty\). From \(A\le1/2\) and the choice of \(m\), it follows that \(A^mr_m\le2A\) and \(r_0\le4A+2B\). Multiply by \(V_0\le(1-\gamma)^{-1}\) and substitute \(a,b,C_{\rm std}\) to obtain the stated rate.
\end{proof}

\begin{proposition}[Bernstein value-error bound for a finite policy library]\label{app:prop-finite-bernstein}
Let \(m=1+\lceil\log_2((1-\gamma)^{-1})\rceil\) and \(\iota=\log\!\big(4(q+1)(m+1)LN_{\rm proj}/\delta\big)\). For \(\Uset_f\ne\emptyset\), put \(n_f=\min_{u\in\Uset_f}n_u\) and suppose \(n_f\ge16(1-\gamma)^{-1}\iota\). With probability at least \(1-\delta\), the following bound holds for every signal with nonempty row support and every \(\pi\in\PiSet\):
\begin{equation}\label{app:eq:finite-bernstein}
 \|V_f^{M,\pi}-V_f^{\widehat M,\pi}\|_\infty
 \le C\left(\sqrt{\frac{\iota}{(1-\gamma)^3n_f}}
          +\frac{\iota}{(1-\gamma)^2n_f}\right).
\end{equation}
The error is zero when \(\Uset_f=\emptyset\).
\end{proposition}

\begin{proof}
If \(\Uset_f=\emptyset\), the locality result gives equality from every initial state. Otherwise fix \(f,k\), and use the projected kernels from Lemma~\ref{app:lem-cone-projection-bernstein}. Define \(g_0(s)=\E_{\pi^k}[f(s,A)\mid s]\), \(v_\ell=(I-\gamma K)^{-1}g_\ell\), and \(g_{\ell+1}=\sqrt{\operatorname{Var}_K(v_\ell)}\). All \(v_\ell\) are nonnegative, projected functions of the true model, fixed before seeing the empirical samples. Also \(v_0\) is the true value of the base policy and \(\widehat v_0=(I-\gamma\widehat K)^{-1}g_0\) is the empirical value of the base policy. Every row in \(\Uset_{f,k}\) has at least \(n_f\) samples.

Apply Lemma~\ref{app:lem-policy-one-step-bernstein} to \(v_0,\ldots,v_m\), and take a union bound over signals and base policies. The total failure probability is bounded by \(2(q+1)(m+1)L N_{\rm proj}e^{-\iota}\le\delta\). On the event, the one-step bound has \(a=\sqrt{2\iota/n_f}\) and \(b=2\iota/(3n_f)\). Lemma~\ref{app:lem-discounted-std} gives \(V_{\ell+1}\le C_{\rm std}V_\ell\), and the condition on \(n_f\) gives \(\gamma a C_{\rm std}=2\sqrt{\iota/((1-\gamma)n_f)}\le1/2\). Lemma~\ref{app:lem-bernstein-recursion} gives \eqref{app:eq:finite-bernstein} for every base policy. The mixture identity extends the bound to \(\PiSet\) on the same event. Averaging over \(\rho\) gives Proposition~\ref{prop:signal-bernstein} of the main paper, even for a policy chosen from the empirical data.
\end{proof}

\subsection{Tightened Planning}

\begin{proposition}[Tightened planning under uniform value transfer]\label{app:prop-tightened-planning}\label{prop:tightened-planning}
Let \(\underline\zeta>0\) be a valid lower bound on the Slater margin. Suppose that, simultaneously for every \(\pi\in\PiSet\), \(|V_r^{M,\pi}(\rho)-V_r^{\widehat M,\pi}(\rho)|\le B_r\) and \(|V_{c_i}^{M,\pi}(\rho)-V_{c_i}^{\widehat M,\pi}(\rho)|\le B_{c_i}\) for every \(i\in[q]\). Let \(B_C=\max_iB_{c_i}\) and assume \(B_C\le\underline\zeta/4\). Suppose that \(\pi_M^\star\in\PiSet\) is true feasible, that \(\pi_M^{\rm sl}\in\PiSet\) satisfies \(V_{c_i}^{M,\pi_M^{\rm sl}}(\rho)\le b_i-\underline\zeta\) for all \(i\in[q]\), and that \(\widehat\pi\) is \(\eta_{\rm plan}\)-optimal for the empirical problem with constraints tightened by \(B_{c_i}\). Then
\begin{equation}\label{eq:strict-reward-bound}
\begin{gathered}
  V_{c_i}^{M,\widehat\pi}(\rho)\le b_i\qquad \forall i\in[q],\\
  V_r^{M,\pi_M^\star}(\rho)-V_r^{M,\widehat\pi}(\rho)
  \le
  2B_r+\frac{2B_C}{\underline\zeta(1-\gamma)}+\eta_{\rm plan}.
\end{gathered}
\end{equation}
\end{proposition}

\begin{proof}
\smallskip\noindent\textbf{Step 1. Transfer tightened feasibility.}
The empirical tightening and the cost-transfer inequality give \(V_{c_i}^{M,\widehat\pi}(\rho)\le V_{c_i}^{\widehat M,\widehat\pi}(\rho)+B_{c_i}\le b_i\), which proves true feasibility.

\smallskip\noindent\textbf{Step 2. Construct an empirical feasible comparator.}
Set \(\lambda=2B_C/\underline\zeta\le1/2\), and let \(\pi^\lambda\) initially randomize between \(\pi_M^\star\) and \(\pi_M^{\rm sl}\), with mass \(\lambda\) on \(\pi_M^{\rm sl}\). By linearity under initial randomization,
\begin{equation}\label{app:eq:auto-056}
  V_{c_i}^{M,\pi^\lambda}(\rho)
  \le
  (1-\lambda)b_i+\lambda(b_i-\underline\zeta)
  =
  b_i-2B_C .
\end{equation}
Therefore \(V_{c_i}^{\widehat M,\pi^\lambda}(\rho)\le b_i-2B_C+B_{c_i}\le b_i-B_{c_i}\), so \(\pi^\lambda\) is feasible for the tightened empirical problem.

\smallskip\noindent\textbf{Step 3. Compare rewards through the empirical problem.}
Empirical \(\eta_{\rm plan}\)-optimality and two reward transfers imply
\begin{equation}\label{app:eq:auto-057}
\begin{aligned}
V_r^{M,\widehat\pi}(\rho)
&\ge
V_r^{\widehat M,\widehat\pi}(\rho)-B_r\\
&\ge
V_r^{\widehat M,\pi^\lambda}(\rho)
-\eta_{\rm plan}-B_r\\
&\ge
V_r^{M,\pi^\lambda}(\rho)
-2B_r-\eta_{\rm plan}.
\end{aligned}
\end{equation}

\smallskip\noindent\textbf{Step 4. Charge the Slater mixture.}
Since all reward values lie in \([0,(1-\gamma)^{-1}]\), the cost of Slater mixing is
\begin{equation}\label{app:eq:auto-058}
\begin{aligned}
V_r^{M,\pi_M^\star}(\rho)-V_r^{M,\pi^\lambda}(\rho)
&=
\lambda\!\left(
V_r^{M,\pi_M^\star}(\rho)-V_r^{M,\pi_M^{\rm sl}}(\rho)
\right)\\
&\le
\frac{2B_C}{\underline\zeta(1-\gamma)} .
\end{aligned}
\end{equation}
Combining the last two displays proves the reward bound in \eqref{eq:strict-reward-bound}.
\end{proof}

\paragraph{The finite-library LP.}
The values of the base policies enter linearly because the mixture selects a base policy only at time zero. Thus the tightened empirical problem is the LP in Algorithm~\ref{alg:safety-dim}. It is feasible on the transfer event by the comparator construction above, and the feasible region is a closed subset of the simplex. An optimal extreme point has at most \(q+1\) positive weights: if it has \(m_+\), there are \(L-m_+\) active nonnegativity constraints, one simplex equality, and at most \(q\) independent active budget constraints. The resulting LP is solvable in polynomial time in its rational input size once the values of the base policies are supplied.

\paragraph{Approximate policy evaluation.}
For Remark~\ref{rem:approximate-branch-evaluation}, the error bounds \(\eta_r,\eta_c\) on individual base policies extend to mixtures by linearity. Relative to the true values, the approximate empirical objective and budgets therefore have radii \(B_r+\eta_r\) and \(B_{c_i}+\eta_c\). Apply Proposition~\ref{app:prop-tightened-planning} with \(\underline{\zeta}=\zeta\) to the approximate LP, for which \(B_C+\eta_c\le\zeta/4\). This gives the stated feasibility and reward bound without assuming an exact empirical model for the approximate numbers.

\paragraph{Conservative row sets.}
In Corollary~\ref{cor:conservative-cones}, all rows in the true cost supports still receive at least \(n(\tau_c)\) samples, and all rows in the true reward support receive at least \(n(\tau_r)\). Thus \eqref{app:eq:finite-bernstein} gives the same radii, while the number of rows sampled at each precision is the size of the corresponding enlarged set.

\subsection{Assembly of the Upper Bound}
\label{app:upper-assembly}

\begin{proof}[Proof of Theorem~\ref{thm:fixed-upper}]
\smallskip\noindent\textbf{Step 1. Set the radii.}
Use the \(\iota\) of Proposition~\ref{app:prop-finite-bernstein} and the targets \(\tau_r=\varepsilon/8\) and \(\tau_c=\min\{\zeta/4,\varepsilon\zeta(1-\gamma)/8\}\). Algorithm~\ref{alg:safety-dim} uses \(n(\tau)\) from \eqref{eq:explicit-row-targets} of the main paper, with \(C\) large enough that the Bernstein radius at this count is at most \(\tau\). Each reward-relevant row receives at least \(n(\tau_r)\) samples, including rows shared with a constraint, and each constraint-relevant row receives at least \(n(\tau_c)\). Proposition~\ref{app:prop-finite-bernstein} gives \(B_r\le\tau_r\) and \(B_{c_i}\le\tau_c\) simultaneously over \(\PiSet\).

\smallskip\noindent\textbf{Step 2. Transfer tightened planning to the true CMDP.}
Apply Proposition~\ref{app:prop-tightened-planning} with \(\underline\zeta=\zeta\). Since \(B_C=\max_i B_{c_i}\le\tau_c\le\zeta/4\), it gives true feasibility and reward loss at most \(2B_r+2B_C/(\zeta(1-\gamma))\le2\tau_r+2\tau_c/(\zeta(1-\gamma))\le\varepsilon\).

\smallskip\noindent\textbf{Step 3. Count primitive samples.}
The total number of primitive samples is \(D_{\rm perf}n_{\rm perf}+D_{\rm safe}n_{\rm safe}\). Since \(0<\varepsilon,\zeta\le(1-\gamma)^{-1}\), we have \(\tau_c=\varepsilon\zeta(1-\gamma)/8\le\tau_r\le(1-\gamma)^{-1}\). At either target the third term in \(n(\tau)\) dominates the first two; the ceiling is absorbed into the same bound. Substitution gives \(n_{\rm perf}=\widetilde O((1-\gamma)^{-3}\varepsilon^{-2})\) and \(n_{\rm safe}=\widetilde O((1-\gamma)^{-5}\varepsilon^{-2}\zeta^{-2})\).
\end{proof}

\section{Proof of Theorem~\ref{thm:dimension-lower} (Lower Bound)}
\label{app:lower}

The hard family uses separate reward and safety selectors. Their transition rows remain disjoint even when every local transition table, including the auxiliary rows, is unknown.

\subsection{Separated-Selector Construction}

\begin{lemma}[Fully unknown separated-selector realization]\label{app:lem-selector-realization}\label{lem:selector-realization}\label{lem:separated-selector-realization}
For every hard-count pair \((d_R,d_C)\), there exists a fully unknown-transition factored CMDP structural specification with one aggregate constraint, two binary state factors \(S^R\in\{w_R,g_R\}\), \(S^C\in\{w_C,b_C\}\), two state-independent action coordinates, and a policy library of size \(L=2+d_R+d_C\). When both transition modules are active, the active dimensions are
\begin{equation}\label{app:eq:auto-080}
\begin{aligned}
  D_{\rm perf}^{\rm act}&=2(d_R+3),&
  D_{\rm safe}^{\rm act}&=2(d_C+3).
\end{aligned}
\end{equation}
Moreover \(N_{\rm proj}\le D_{\rm perf}^{\rm act}+D_{\rm safe}^{\rm act}\) when both modules are active. In the hard family below, the library contains a Slater base policy with margin \(\zeta\), and each alternative differs from the base model in exactly one primitive row. If one displayed dimension is zero, we delete its transition module as described below.
\end{lemma}

\begin{proof}
Let the state be \(S=(S^R,S^C)\), where \(S^R\in\{w_R,g_R\}\) and \(S^C\in\{w_C,b_C\}\), and let \(\rho=\delta_{(w_R,w_C)}\). The reward action coordinate is
\(\mathcal A^R=\{\mathtt{ref},\mathtt{sl},\mathtt{safe}\}\cup[d_R]\),
and the safety action coordinate is
\(\mathcal A^C=\{\mathtt{ref},\mathtt{sl},\mathtt{neutral}\}\cup[d_C]\).
The global action is \(A=(A^R,A^C)\). The two transition factors are
\(P_R(s^{R\prime}\mid s^R,a^R), \qquad P_C(s^{C\prime}\mid s^C,a^C)\),
so their scopes are \(Z_R=\{S^R,A^R\}\) and \(Z_C=\{S^C,A^C\}\). Every base policy is state independent, hence the policy neighborhoods are empty. The library consists of
\begin{equation}\label{app:eq:auto-081}
  \pi^{\rm ref}=(\mathtt{ref},\mathtt{ref}),
  \qquad
  \pi^{\rm sl}=(\mathtt{sl},\mathtt{sl}),
\end{equation}
\begin{equation}\label{app:eq:auto-082}
\begin{aligned}
  \pi^{R,i}&=(i,\mathtt{neutral}), && i\in[d_R],\\
  \pi^{C,j}&=(\mathtt{safe},j), && j\in[d_C].
\end{aligned}
\end{equation}
Thus \(L=2+d_R+d_C\).

The absorbing rows satisfy \(P_R(g_R\mid g_R,a^R)=1\) and \(P_C(b_C\mid b_C,a^C)=1\) for every local action. From the waiting states, all noncandidate actions are model-invariant self-loops; candidate rows are specified below. All rows are statistically unknown to the learner. Model-invariant means only that their numerical values agree across the base and alternative models.

The reward signal depends only on \((S^R,A^R)\), and the cost signal depends only on \((S^C,A^C)\). Because the policy neighborhoods are empty and neither transition factor has the other state coordinate as a parent, the closed-loop cones are \(K_r=\{R\}\) and \(K_c=\{C\}\). Hence
\begin{equation}\label{app:eq:auto-083}
\begin{aligned}
  \Uset_{\rm perf}
  &=
  \{(R,z):z\in\mathcal S^R\times\mathcal A^R\},\\
  \Uset_{\rm safe}
  &=
  \{(C,z):z\in\mathcal S^C\times\mathcal A^C\}.
\end{aligned}
\end{equation}
The row dimensions follow because both state alphabets have size two. The projected configurations are \(\mathcal S^R\times\mathcal A^R\) for reward and \(\mathcal S^C\times\mathcal A^C\) for cost. Hence the maximum projected configuration count is at most the sum of the two row dimensions.
\end{proof}

\paragraph{Parameter setup.}
Write \(h=1-\gamma\) and \(p_0=h/(2\gamma)\). The discounted occupancy of an absorbing state, starting from a waiting state with jump probability \(p\), satisfies \(\Phi(p)=\gamma[(1-p)\Phi(p)+p/h]\), so \(\Phi(p)=\gamma p/[h(h+\gamma p)]\). Set \(G=B=1/(4h)\), \(g=8\varepsilon\), \(\Delta_V=32\varepsilon\zeta/G\), and \(\alpha_R=\alpha_C=1/4\). Take \(p_R^-=p_C^-=p_0\) and choose the upper probabilities by
\begin{equation}\label{app:eq:selector-perturbations}
\begin{aligned}
 \alpha_R[\Phi(p_R^+)-\Phi(p_R^-)]&=2g,\\
 \alpha_C[\Phi(p_C^+)-\Phi(p_C^-)]&=\Delta_V .
\end{aligned}
\end{equation}

\paragraph{Base model and alternatives.}
The reward signal is \(r(s,a)=r_R(s^R,a^R)\), where
\begin{equation}\label{app:eq:auto-093}
\begin{aligned}
  r_R(\cdot,\mathtt{ref})&=(1-\gamma)G,\\
  r_R(\cdot,\mathtt{sl})&=0,\\
  r_R(\cdot,\mathtt{safe})&=(1-\gamma)(G+g),
\end{aligned}
\end{equation}
and, for \(i\in[d_R]\),
\begin{equation}\label{app:eq:auto-094}
\begin{aligned}
  r_R(s^R,i)&=q_R+\alpha_R\one\{s^R=g_R\},\\
  q_R&=(1-\gamma)\{G-g-\alpha_R\Phi(p_R^-)\}.
\end{aligned}
\end{equation}
The single cost signal is \(c(s,a)=c_C(s^C,a^C)\) with budget \(b=B\), where
\begin{equation}\label{app:eq:auto-095}
\begin{aligned}
  c_C(\cdot,\mathtt{ref})&=(1-\gamma)B,\\
  c_C(\cdot,\mathtt{sl})&=(1-\gamma)(B-\zeta),\\
  c_C(\cdot,\mathtt{neutral})&=(1-\gamma)B,
\end{aligned}
\end{equation}
and, for \(j\in[d_C]\),
\begin{equation}\label{app:eq:auto-096}
\begin{aligned}
  c_C(s^C,j)&=q_C+\alpha_C\one\{s^C=b_C\},\\
  q_C&=(1-\gamma)\{B-\alpha_C\Phi(p_C^-)\}.
\end{aligned}
\end{equation}
For every reward candidate \(i\), the base model \(M_0\) uses \(P_R(g_R\mid w_R,i)=p_R^-\), while alternative \(M_{R,i}\) replaces this row by \(p_R^+\). For every safety candidate \(j\), the base model uses \(P_C(b_C\mid w_C,j)=p_C^+\), while alternative \(M_{C,j}\) replaces this row by \(p_C^-\). Write \(M_u\) for the alternative that changes only hard row \(u\).

\begin{lemma}[Validity of the separated-selector parameters]\label{lem:selector-parameter-validity}
There exists a universal constant \(c_0>0\) such that, whenever \(\gamma\in[1/2,1)\), \(0<\varepsilon\le c_0\), and \(0<\zeta\le c_0(1-\gamma)^{-1}\), the probabilities solving \eqref{app:eq:selector-perturbations} exist and satisfy
\(p_R^\pm,p_C^\pm\in[p_0/2,3p_0/2]\). All one-step reward and cost values lie in \([0,1]\), and \(0<\Delta_V\le\zeta/4\).
\end{lemma}

\begin{proof}
For \(p\in[p_0/2,3p_0/2]\), put \(x=\gamma p/h\in[1/4,3/4]\). Then \(\Phi(p)=h^{-1}x/(1+x)\), and hence
\(\frac{1}{5h} \le \Phi(p) \le \frac{3}{7h}\).
These bounds give
\(\frac{1}{7h} \le G-\alpha_R\Phi(p) \le \frac{1}{5h}\).
Consequently, the signal offsets satisfy
\begin{equation}\label{app:eq:auto-090}
\begin{aligned}
  q_R
  &=h\{G-g-\alpha_R\Phi(p_R^-)\}
  \in[1/7-8h\varepsilon,\;1/5-8h\varepsilon],\\
  q_C
  &=h\{B-\alpha_C\Phi(p_C^-)\}\in[1/7,1/5].
\end{aligned}
\end{equation}
After taking \(c_0\le1/112\), \(0\le q_R,q_C\le1/5\), and therefore \(0\le q_R+\alpha_R\one\{S^R=g_R\}\le9/20\) and \(0\le q_C+\alpha_C\one\{S^C=b_C\}\le9/20\). The remaining one-step signals satisfy \(hG=hB=1/4\), \(h(G+g)=1/4+8h\varepsilon\le1\), and \(h(B-\zeta)=1/4-h\zeta\in[0,1]\) after decreasing \(c_0\).

Moreover, \(\Phi'(p)=\gamma/(h+\gamma p)^2\), so on \([p_0/2,3p_0/2]\),
\(\frac{16\gamma}{49h^2} \le \Phi'(p) \le \frac{16\gamma}{25h^2}\).
In particular, \(\Phi(3p_0/2)-\Phi(p_0)\) is at least a universal constant times \(h^{-1}\). Both target increments \(2g/\alpha_R\) and \(\Delta_V/\alpha_C\) are smaller than this difference for sufficiently small \(c_0\), using \(\varepsilon\le c_0\) and \(h\zeta\le c_0\). Continuity and monotonicity give the required probabilities in \([p_0,3p_0/2]\); the derivative bounds then give
\begin{equation}\label{app:eq:auto-091}
  p_R^+-p_R^-=\Theta(\varepsilon h^2),
  \qquad
  p_C^+-p_C^-=\Theta(\varepsilon\zeta h^3).
\end{equation}
Finally,
\(\Delta_V=\frac{32\varepsilon\zeta}{G}=128h\varepsilon\zeta\le\frac{\zeta}{4}\)
after taking \(c_0\le1/512\).
\end{proof}

\paragraph{Values of the base policies.}
Starting from the waiting states, the discounted value of each constant term is its one-step value divided by \(h\). Each absorbing-state indicator contributes \(\Phi(p)\). Thus the values of the base policies are
\begin{equation}\label{app:eq:auto-097}
\begin{aligned}
  (V_r,V_c)(\pi^{\rm ref})&=(G,B),\\
  (V_r,V_c)(\pi^{\rm sl})&=(0,B-\zeta),\\
  (V_r,V_c)_{M_0}(\pi^{R,i})&=(G-g,B),\\
  (V_r,V_c)_{M_{R,i}}(\pi^{R,i})&=(G+g,B),\\
  (V_r,V_c)_{M_0}(\pi^{C,j})&=(G+g,B+\Delta_V),\\
  (V_r,V_c)_{M_{C,j}}(\pi^{C,j})&=(G+g,B).
\end{aligned}
\end{equation}
\begin{lemma}[Boundary-dimension realizations]\label{lem:boundary-dimensions}
If the displayed performance dimension is zero, omit the reward state and reward-transition factor. Retain
\(\mathcal A^R=\{\mathtt{ref},\mathtt{sl},\mathtt{safe}\}\)
and use the known state-independent reward table
\begin{equation}\label{app:eq:auto-084}
  r^0(a^R)=
  \begin{cases}
  (1-\gamma)G, & a^R=\mathtt{ref},\\
  0, & a^R=\mathtt{sl},\\
  (1-\gamma)(G+g), & a^R=\mathtt{safe}.
  \end{cases}
\end{equation}
Then the reward cone has no transition rows and \(D_{\rm perf}=0\). If the displayed safety dimension is zero, omit the constraint state and constraint-transition factor. Retain
\(\mathcal A^C=\{\mathtt{ref},\mathtt{sl},\mathtt{neutral}\}\)
and use the known state-independent cost table
\begin{equation}\label{app:eq:auto-085}
  c^0(a^C)=
  \begin{cases}
  (1-\gamma)B, & a^C=\mathtt{ref},\\
  (1-\gamma)(B-\zeta), & a^C=\mathtt{sl},\\
  (1-\gamma)B, & a^C=\mathtt{neutral}.
  \end{cases}
\end{equation}
Then the safety cone has no transition rows and \(D_{\rm safe}=0\). If both dimensions are zero, the specification with just the reference and Slater policies suffices; a dummy state factor may be included outside both cones.
\end{lemma}

\begin{proof}
In the first case, the reward signal is a table of the reward selector only, so changing or sampling transition rows cannot affect reward values; the reference, Slater, and safety-candidate rewards are exactly \(G\), \(0\), and \(G+g\). The cost module is unchanged, so the feasibility and decoding identities for safety alternatives are unchanged. In the second case, the cost signal is a table of the safety selector only, so the reference and neutral base policies have cost \(B\) and the Slater base policy has cost \(B-\zeta\); the reward module is unchanged, so the reward-candidate identities remain unchanged. Removing both modules removes all hard rows, and the displayed lower bound equals zero.
\end{proof}

\begin{lemma}[Separated-selector KL scales]\label{lem:separated-selector-kl}
For the perturbations in \eqref{app:eq:selector-perturbations}, the one-sample divergences of the hard reward and safety transition rows satisfy
\begin{equation}\label{app:eq:auto-086}
  \kappa_R=O(\varepsilon^2(1-\gamma)^3),
  \qquad
  \kappa_C=O(\varepsilon^2\zeta^2(1-\gamma)^5).
\end{equation}
\end{lemma}

\begin{proof}
The perturbation sizes are given in \eqref{app:eq:auto-091}, and \(p_0=\Theta(h)\). Because all probabilities lie in \([p_0/2,3p_0/2]\), the Bernoulli inequality
\(\mathrm{KL}(\mathrm{Ber}(p)\Vert\mathrm{Ber}(q)) \le C\frac{(p-q)^2}{p_0}\)
proves both claims.
\end{proof}

\begin{lemma}[Separated-selector decoding geometry]\label{lem:separated-selector-decoder}
Let a learner output mixture weights
\begin{equation}\label{app:eq:auto-087}
  \lambda_{\rm ref},\lambda_{\rm sl},
  \{\lambda_{R,i}\}_{i=1}^{d_R},
  \{\lambda_{C,j}\}_{j=1}^{d_C}.
\end{equation}
On every feasible \(\varepsilon\)-optimal output event, \(\lambda_{\rm ref}>1/2\) under the base model \(M_0\), while \(\lambda_u>1/2\) under the alternative \(M_u\) associated with hard row \(u\).
\end{lemma}

\begin{proof}
Use the values of the base policies in \eqref{app:eq:auto-097} and write \(W_R=\sum_i\lambda_{R,i}\), \(W_C=\sum_j\lambda_{C,j}\). Under \(M_0\), feasibility gives \(\lambda_{\rm sl}\zeta\ge W_C\Delta_V\). The reward is
\(G-G\lambda_{\rm sl}-gW_R+gW_C\),
and hence
\begin{equation}\label{app:eq:auto-088}
  V_r
  \le
  G-gW_R-\left(\frac{G\Delta_V}{\zeta}-g\right)W_C
  =
  G-8\varepsilon W_R-24\varepsilon W_C.
\end{equation}
Thus \(\varepsilon\)-optimality implies \(W_R\le1/8\) and \(W_C\le1/24\). Using the unreduced reward identity and \(V_r\ge G-\varepsilon\) gives \(\lambda_{\rm sl}\le1/12\) after decreasing \(c_0\). Therefore \(\lambda_{\rm ref}>1/2\).

Fix an alternative \(M_u\). Candidate \(u\) is feasible with reward \(G+g\). Let \(W_R^{-u}\) and \(W_C^{-u}\) denote the masses on other reward and safety candidates. Feasibility and \(\varepsilon\)-optimality imply
\begin{equation}\label{app:eq:auto-089}
  \lambda_{\rm sl}(G+g)+g\lambda_{\rm ref}+2gW_R^{-u}\le\varepsilon,
  \qquad
  W_C^{-u}\Delta_V\le\lambda_{\rm sl}\zeta .
\end{equation}
Therefore \(\lambda_{\rm sl}\le1/8\), \(\lambda_{\rm ref}\le1/8\), \(W_R^{-u}\le1/16\), and \(W_C^{-u}\le1/32\), which yields \(\lambda_u>1/2\).
\end{proof}

\paragraph{Boundary convention for Theorem~\ref{app:thm-one-aggregate-local-lb}.}
Whenever a displayed transition dimension is zero, the phrase ``separated-selector specification'' in Theorem~\ref{app:thm-one-aggregate-local-lb} refers to the boundary-modified construction of Lemma~\ref{lem:boundary-dimensions}. The deleted module contains no hard transition atom, while the remaining reference, Slater, and candidate value identities are exactly those used by the decoder.

\begin{theorem}[Matching fully unknown primitive-sample lower bound]\label{thm:appendix-fixed-budget-lower}\label{app:thm-one-aggregate-local-lb}\label{thm:separated-selector-lower}
There are universal constants \(c,c_0>0\) such that, for every \(\gamma\in[1/2,1)\), \(0<\varepsilon\le c_0\), \(0<\zeta\le c_0(1-\gamma)^{-1}\), and nonnegative integer hard counts \(d_R,d_C\), the separated-selector family of Lemmas~\ref{app:lem-selector-realization} and \ref{lem:boundary-dimensions} has the following property. Every possibly randomized and adaptive learner that uses at most \(N\) primitive samples almost surely and returns a policy in \(\PiSet\) that is feasible in the true CMDP and \(\varepsilon\)-optimal among feasible policies in \(\PiSet\) with probability at least \(2/3\) on every model in the family must satisfy
\begin{equation}\label{app:eq:auto-092}
N
\ge
c\left(
  \frac{d_R}{(1-\gamma)^3\varepsilon^2}
  +
  \frac{d_C}{(1-\gamma)^5\varepsilon^2\zeta^2}
  \right).
\end{equation}
\end{theorem}

\begin{proof}
\smallskip\noindent\textbf{Step 1. Decode the changed row.}
Let \(\mathcal H=\{(R,i):i\in[d_R]\}\dot\cup\{(C,j):j\in[d_C]\}\), with the convention \(\lambda_{(R,i)}=\lambda_{R,i}\) and \(\lambda_{(C,j)}=\lambda_{C,j}\). Lemma~\ref{lem:separated-selector-decoder} shows that every successful output decodes the changed row by the rule that \(M_0\) produces \(\lambda_{\rm ref}>1/2\), while \(M_u\) produces \(\lambda_u>1/2\). Let \(E_u=\{\lambda_u>1/2\}\). Uniform success with probability at least \(2/3\) gives \(\Prob_{M_0}(E_u)\le1/3\) and \(\Prob_{M_u}(E_u)\ge2/3\) for every hard row \(u\).

\smallskip\noindent\textbf{Step 2. Apply the adaptive change of measure.}
Pad stopped transcripts to \(N\) rounds with deterministic dummy observations, and include the learner's random seed, which has the same law in both models. Conditional on the history and seed, the query rule is the same in both models, and only observations from row \(u\) have different conditional laws. If \(N_u\) is its sample count, the KL chain rule and data processing yield
\begin{equation}\label{app:eq:auto-099}
  \E_{M_0}N_u\,\kappa_u
  \ge
  \mathrm{kl}\!\left(\Prob_{M_0}(E_u),\Prob_{M_u}(E_u)\right)
  \ge
  \mathrm{kl}(1/3,2/3),
\end{equation}
where \(\kappa_u\) is the one-sample KL for row \(u\). Summing over \(u\in\mathcal H\), using \eqref{app:eq:auto-086} and \(\sum_{u\in\mathcal H}N_u\le N\) almost surely, gives
\begin{equation}\label{app:eq:auto-100}
\begin{aligned}
  N
  &\ge
  \E_{M_0}\!\left[
  \sum_{u\in\mathcal H}N_u
  \right]\\
  &\ge
  c\left(
  \frac{d_R}{(1-\gamma)^3\varepsilon^2}
  +
  \frac{d_C}{(1-\gamma)^5\varepsilon^2\zeta^2}
  \right).
\end{aligned}
\end{equation}
This establishes Theorem~\ref{thm:appendix-fixed-budget-lower}.
\end{proof}

\begin{proof}[Proof of Theorem~\ref{thm:dimension-lower}]
\smallskip\noindent\textbf{Step 1. Choose hard dimensions.}
If \(D_{\rm perf}=D_{\rm safe}=0\), the displayed lower bound is trivial. Otherwise choose hard counts componentwise. For a nonzero displayed performance dimension, set \(d_R=\lfloor D_{\rm perf}/2\rfloor-3\); for a zero displayed performance dimension, use the boundary construction in Lemma~\ref{lem:boundary-dimensions} and set \(d_R=0\). Define \(d_C\) analogously from \(D_{\rm safe}\). The universal threshold \(D_0\) ensures \(d_R=\Omega(D_{\rm perf})\) and \(d_C=\Omega(D_{\rm safe})\) whenever the corresponding displayed dimension is nonzero.

\smallskip\noindent\textbf{Step 2. Verify structural membership.}
Lemmas~\ref{app:lem-selector-realization} and \ref{lem:boundary-dimensions} verify that the resulting fully unknown-transition separated-selector specification has constant transition-scope width, one aggregate constraint, \(L=O(1+D_{\rm perf}+D_{\rm safe})\), \(N_{\rm proj}=O(1+D_{\rm perf}+D_{\rm safe})\), \(q=1\), and actual dimensions bounded by the displayed dimensions. The same dimension identities give \(D_{\rm perf}(\Sigma_D)=\Theta(D_{\rm perf})\) and \(D_{\rm safe}(\Sigma_D)=\Theta(D_{\rm safe})\) whenever the displayed dimension is nonzero, while Lemma~\ref{lem:boundary-dimensions} gives exact zero dimensions in the boundary cases.

\smallskip\noindent\textbf{Step 3. Invoke the separated-selector theorem.}
By the boundary convention above, Theorem~\ref{app:thm-one-aggregate-local-lb} applies verbatim when one displayed dimension is zero: the deleted module contributes neither a hard atom nor an active transition row, and Lemma~\ref{lem:boundary-dimensions} preserves all value identities used by the remaining decoder. Theorem~\ref{app:thm-one-aggregate-local-lb} gives the stated primitive-sample lower bound after absorbing rounding constants into \(c\).
\end{proof}

\section{Extensions}
\label{app:extensions}

\subsection{Unknown Reward and Cost Tables}
\label{app:unknown-reward-cost}

Write \(\Uset^P\) for the transition rows \(\Uset\) of the main paper and \(\Uset^D\) for the unknown entries of the local reward and cost tables. A scalar query to \(u=(f,\ell,z)\) gives an independent observation with mean \(f_\ell(z)\). For each local term, assume the learner knows a valid interval of diameter \(a_{f,\ell}\), the centered observations are \(a_{f,\ell}\)-sub-Gaussian, and \(\sum_{\ell\in\mathcal F_f}a_{f,\ell}\le1\). Known entries are inserted exactly. Let \(D_r^D\) count the unknown reward entries and \(D_c^D\) the unknown cost entries across all constraints.

\begin{lemma}[Scalar transfer]\label{app:lem-scalar-transfer}
Let \(n_f^D\ge1\) be a lower bound on the sample count of every unknown entry of \(f\). If \(\iota_D\ge\log(2\max\{1,D_r^D+D_c^D\}/\delta_D)\), then with probability at least \(1-\delta_D\), for every signal \(f\), replacing \(f\) by its empirical estimate changes its value by at most \((1-\gamma)^{-1}\sqrt{2\iota_D/n_f^D}\) under any policy and any fixed transition model. The error is zero if the signal has no unknown entries.
\end{lemma}

\begin{proof}
Use empirical means, clipped entrywise to the known intervals. For an entry \(u=(f,\ell,z)\) with \(n_u\) samples, the sub-Gaussian mean bound gives error at most \(a_{f,\ell}\sqrt{2\iota_D/n_u}\) except with probability \(2e^{-\iota_D}\); clipping cannot increase its error. Union bound over the unknown entries. At any state--action pair, the errors in the local terms sum to at most \(\sqrt{2\iota_D/n_f^D}\sum_\ell a_{f,\ell}\). The value bound follows by summing this uniform bound over discounted time, so the conclusion also applies in the empirical transition model.
\end{proof}

\begin{corollary}[Sample complexity with unknown reward and cost tables]\label{cor:unknown-scalars}
Under the hypotheses of Theorem~\ref{thm:fixed-upper}, with the scalar oracle and amplitude assumption above in place of known reward and cost functions, a feasible \(\varepsilon\)-optimal policy can be learned with probability at least \(1-\delta\) using
\begin{equation}\label{app:eq:unknown-scalar-count}
\begin{aligned}
\widetilde O\Bigg(
 &\frac{D_{\rm perf}}{(1-\gamma)^3\varepsilon^2}
 +\frac{D_{\rm safe}}{(1-\gamma)^5\varepsilon^2\zeta^2}\\
 &+\frac{D_r^D}{(1-\gamma)^2\varepsilon^2}
 +\frac{D_c^D}{(1-\gamma)^4\varepsilon^2\zeta^2}
\Bigg)
\end{aligned}
\end{equation}
primitive samples.
\end{corollary}

\begin{proof}
Use the transition counts of Algorithm~\ref{alg:safety-dim} with targets \(\tau_r/2,\tau_c/2\) and failure probability \(\delta/2\). For the scalar counts, take \(\lceil 8\iota_D/((1-\gamma)^2\tau^2)\rceil\) per unknown entry at target \(\tau_r\) for reward or \(\tau_c\) for cost, with \(\delta_D=\delta/2\). To compare the true and fully empirical values, first change the transition model with the true signal fixed, then change the signal in the empirical transition model. Proposition~\ref{app:prop-finite-bernstein} and Lemma~\ref{app:lem-scalar-transfer} bound these two changes by half the target each. Apply Proposition~\ref{app:prop-tightened-planning} to the combined radii. The scalar counts and the identity \(\tau_c=\varepsilon\zeta(1-\gamma)/8\) give the last two terms of \eqref{app:eq:unknown-scalar-count}.
\end{proof}

\subsection{Weighted Synchronous Sampling}

A global simulator call specifies a full state--action assignment and returns one sample for each compatible local atom. For transition rows the call returns independent coordinates from the factored next-state law. Calls are fresh conditional on their assignments. If scalar entries are queried as well, each entry must have fresh marginal observations across calls.

\begin{proposition}[Realizing prescribed local counts]\label{app:prop-weighted-sync}
Let \(0=b_0<b_1<\cdots<b_J\) be the distinct levels of a deterministic target vector \(n\), including zero. At level \(j\), color the conflict graph on atoms with \(n_u\ge b_j\); two atoms conflict if their assignments disagree on a shared coordinate. If this coloring uses \(\chi_j\) classes, the local counts can be realized using
\begin{equation}\label{eq:w-sync-cost}
 Q(n)=\sum_{j=1}^J(b_j-b_{j-1})\chi_j\le\sum_u n_u
\end{equation}
global calls.
\end{proposition}

\begin{proof}
Within a color class the assignments agree on all overlaps. Combine them and fill unspecified coordinates arbitrarily to obtain one global assignment. Query it \(b_j-b_{j-1}\) times for every class at level \(j\). An atom with \(n_u=b_k\) appears in one class at each level \(j\le k\); retaining only these designated observations gives \(\sum_{j\le k}(b_j-b_{j-1})=n_u\) samples. Since \(\chi_j\) is at most the number of active atoms, summing level by level gives the upper bound in \eqref{eq:w-sync-cost}.

The schedule and the retained indices are deterministic. Across calls the data are fresh, and within a call the transition coordinates are independent. At most one row per transition coordinate is retained from any call. The resulting transition samples therefore satisfy the product-Bernstein independence requirement. The scalar union bound only needs freshness for each individual entry. The bound gives the global-call cost of realizing the prescribed local counts \(n\).
\end{proof}

\subsection{Nonuniform Allocation}

Suppose that fixed coefficients \(a_u^f\ge0\) bound the uniform value error for signal \(f\) by \(B_f(n)\le\sum_u a_u^f/\sqrt{n_u}\) on a common confidence event for the chosen counts. A term with \(a_u^f=0\) is omitted, including when \(n_u=0\). The coefficients can depend on the structure, not on the data used to estimate the model.

One conservative example follows from a one-step product perturbation. For each sampled transition row \(u=(j,z)\), a union bound over subsets of \(\Sset_j\) and over rows gives a TV radius \(C\sqrt{(|\Sset_j|+\iota_{\rm TV})/n_u}\), with \(\iota_{\rm TV}\) logarithmic in the number of rows and inverse failure probability. For a base policy, change the local kernels in its projected product one at a time. Each change multiplies its TV radius by the span of the true continuation value, at most \((1-\gamma)^{-1}\). The Bellman comparison then sums this one-step error with factor \(\gamma/(1-\gamma)\). Taking the sum over all rows in \(\Uset_f\) bounds the error for every base policy and hence every mixture. Thus \(a_{(j,z)}^f=C\gamma(1-\gamma)^{-2}\sqrt{|\Sset_j|+\iota_{\rm TV}}\) on \(\Uset_f\) and zero elsewhere is one choice. For unknown scalar entries, the proof of Lemma~\ref{app:lem-scalar-transfer} similarly gives coefficients \((1-\gamma)^{-1}a_{f,\ell}\sqrt{2\iota_D}\). This TV bound gives explicit allocation weights, at the cost of a looser rate than the Bernstein bound in Theorem~\ref{thm:fixed-upper}.

\begin{lemma}[Single-signal allocation]\label{app:lem-single-allocation}
For \(\tau>0\) and nonnegative coefficients \(a_u\), the minimum of \(\sum_u n_u\) over nonnegative real counts with \(\sum_u a_u/\sqrt{n_u}\le\tau\) is \((\sum_u a_u^{2/3})^3/\tau^2\). It is attained by \(n_u=a_u^{2/3}(\sum_v a_v^{2/3})^2/\tau^2\).
\end{lemma}

\begin{proof}
The all-zero case has value zero. Otherwise, H\"older's inequality on the positive coefficients gives
\[
 \sum_u a_u^{2/3}
 \le
 \left(\sum_u a_u/\sqrt{n_u}\right)^{2/3}
 \left(\sum_u n_u\right)^{1/3}.
\]
The claimed counts make this inequality and the constraint tight. Zero coefficients need no samples.
\end{proof}

\begin{corollary}[Allocation across signals]\label{app:cor-multi-allocation}
Use targets \(\tau_r,\tau_c\) as in Algorithm~\ref{alg:safety-dim}. Solve each continuous single-signal problem and round up their componentwise maximum. With \(S_f=(\sum_u(a_u^f)^{2/3})^3\), the resulting counts satisfy all targets and use at most
\begin{equation}\label{app:eq:soft-allocation-count}
 \frac{S_r}{\tau_r^2}+\sum_{i=1}^q\frac{S_{c_i}}{\tau_c^2}
 +|\Uset^P\cup\Uset^D|
\end{equation}
primitive samples. Omitting \(\Uset^D\) gives the known-scalar case.
\end{corollary}

\begin{proof}
The joint vector dominates each single-signal optimum. Each signal bound is decreasing in its counts, so \(B_r\le\tau_r\) and \(B_{c_i}\le\tau_c\). The maximum is at most the sum of the individual counts, and integer rounding costs at most one per atom. This gives \eqref{app:eq:soft-allocation-count}. Proposition~\ref{app:prop-tightened-planning} transfers the guarantee to the returned policy on the common confidence event. Under the stronger simulator, the same counts can be collected by Proposition~\ref{app:prop-weighted-sync}.
\end{proof}

\subsection{Larger Policy Classes}

\paragraph{Transfer through a finite cover.}
Suppose a compact class \(\mathcal B\) of local-product policies respects common neighborhoods \(W_h\), so the cones computed from these neighborhoods cover every base policy. Set \(d_\infty(\pi,\pi')=\sup_s\TV(\pi(\cdot\mid s),\pi'(\cdot\mid s))\). If \(\mathcal B_\eta\) is an \(\eta\)-net for this metric, apply Proposition~\ref{app:prop-finite-bernstein} to the net, replacing \(L\) by \(|\mathcal B_\eta|\) in the logarithmic factor and sampling the common cone supports.

In either the true or empirical model, \(d_\infty(\pi,\pi')\le\eta\) implies \(\|V_f^\pi-V_f^{\pi'}\|_\infty\le 2\eta/(1-\gamma)^2\). To see this, changing the action distribution changes the expected immediate signal by at most \(\eta\) and the next-state expectation of any value in \([0,(1-\gamma)^{-1}]\) by at most \(\eta/(1-\gamma)\). The Bellman comparison sums these errors with multiplier \((1-\gamma)^{-1}\). Comparing each base policy to its net representative in both models thus adds at most \(4\eta/(1-\gamma)^2\) to the Bernstein radius. The comparison is uniform and extends to all time-zero mixtures. Taking \(\eta\le (1-\gamma)^2\min\{\tau_r,\tau_c\}/8\) and using half the transfer targets on the net gives the same planning guarantee, assuming access to a planner on the larger class.

For the full local-product class, the conditional distribution at each local observation is a simplex over \(\Aset_h\). Cover each such simplex in TV at radius \(\eta/m\). TV between products is bounded by the sum of the factor TV distances, so the product cover is an \(\eta\)-net. A simplex with \(|\Aset_h|\) outcomes has an \(\eta/m\)-net of size at most \((Cm/\eta)^{|\Aset_h|-1}\), by a volume packing bound in its affine hull. Hence the logarithmic net size is at most \(C\sum_h|\Sset[W_h]|(|\Aset_h|-1)\log(Cm/\eta)\). For a subclass, choosing one class representative per cover ball changes only a constant in the radius. Compactness and continuity of values of the base policies make their convex hull in \(\mathbb R^{q+1}\) compact, so the optimum over mixtures is attained.

\section{Additional Experimental Details and Results}
\label{app:experiments}

\subsection{Metrics and query accounting}

The empirical planner returns no policy if its tightened feasible set is empty. The returned-policy rate is the fraction of seeds that produce a policy. The conditional safety rate is the fraction of returned policies whose benchmark cost is at most the budget. The feasible-output rate is the fraction of all seeds that produce a policy meeting that budget. For the storage and queueing tasks, we compute benchmark rewards and costs directly from the true factor distributions. Mean violations and reward gaps are computed over returned policies.

The storage and queueing experiments estimate factor means from samples. A row-equivalent budget charges the corresponding schedule for four rows per factor and assumes no query reuse. It does not count independent draws from four separate row estimators. The schedules use \(N_{\rm safety}=\lceil N_{\rm reward}/\zeta^2\rceil\). The policy-learning experiments use 50 fixed seeds per setting. In the appendix figures for the single-policy storage and queue-network sweeps, feasible-output error bars are \(1.96\) estimated binomial standard errors, which vanish at 0 or 50 successes. The rate intervals in the main paper, including those in Figure~\ref{fig:additional-budget-sweeps}, are pointwise 95\% Wilson intervals.

\subsection{IEEE-14 Storage Control}
\label{app:ieee14-storage}

The IEEE-14 storage benchmark uses bus 14 and monitors lines 9--14 and 13--14. We solve the DC susceptance system with bus 1 as slack. Remote factors are assigned cyclically to non-slack buses and weighted by the sum of absolute flow sensitivities on the two monitored lines, with an offset increasing linearly from 0 to \(0.02\) across the factors before normalization.

There are two local factors (load and price) and \(80\) remote factors. Each has regimes with values \((0.20,0.45,0.70,1.00)\). Load and price have probabilities \((0.12,\allowbreak 0.23,\allowbreak 0.35,\allowbreak 0.30)\) and \((0.30,\allowbreak 0.32,\allowbreak 0.25,\allowbreak 0.13)\), respectively. The remote probabilities are softmaxes of the logits \((1.70,2.20,1.80,1.10)\) perturbed by independent \(0.38\)-standard-deviation Gaussian noise, generated once with seed 2027. Empirical means use multinomial counts from the assigned number of samples.

For charge and discharge thresholds \(t_c,t_d\) on the \(17\times17\) grid in \([0,1]^2\), put \(u=1-0.55t_c\), \(v=0.15+0.85t_d\), and \(\alpha=0.20+0.80(0.72v+0.28u)\). Write \(p\) for mean price, \(\mu\) for the mean across remote factors, and \(\ell\) for mean local load. The pressure \(H_k\) equals \(\ell\) when \(k=0\), and \(0.58\ell+0.42\mu_k\) otherwise, where \(\mu_k\) is the normalized sensitivity-weighted mean over the first \(k\) remote factors. The two scores for each grid pair are
\begin{equation}\label{app:eq:storage-scores}
\begin{aligned}
 R={}&0.15+0.58\alpha(0.65p+0.35\mu)\\
     &+0.030u(1-p)-0.10\alpha^2,\\
 C={}&0.20+0.62\alpha H_k+0.05u-0.050vp.
\end{aligned}
\end{equation}
All remote factors enter the reward. To vary the size of the safety cone, the benchmark defines the cost using local load and price plus the first \(k\in\{0,1,5,20,40,80\}\) remote factors. The DC power-flow sensitivities determine the weights within this subset, not which factors the benchmark includes. At \(k=80\), every remote factor enters the constraint and SCTL uses the all-transition strict allocation.

\paragraph{Matched-budget comparison and joint criterion.} We fix \(k=5\) and use seed \(62027+97s\) for trial \(s\in\{0,\ldots,49\}\). With \(n\in\{40,80,160,320\}\), SCTL assigns \(n\) draws per reward-only factor and \(\lceil n/\zeta^2\rceil\) per safety factor (\(\zeta=0.1\)). For the resulting row-equivalent cap \(B\), the uniform schedule takes \(\lfloor B/(4\cdot82)\rfloor\) draws per factor, using at most \(B\). Both methods use the same cost formula and solve the empirical mixture LP with tightening margin \(3.5\sqrt{7/n_{\min}}\), where \(n_{\min}\) is the smallest count of the seven cost-relevant factors. This tightening margin uses the seven cost-relevant factors in both methods; the single-policy sweep below uses the number of factors assigned to the safety scale. A larger tightening margin may still result from fewer samples per cost-relevant factor at the same total budget.

Both planners use the same 289 base policies. With one budget, an optimum is either a feasible base policy or a mixture of two base policies on opposite sides of the limit, with weights chosen to meet the budget exactly. We solve the same LP with the benchmark rewards and costs to find the best feasible mixture. Joint success requires cost at most \(0.55\) and reward gap at most \(0.03\), with a conservative \(10^{-10}\) numerical tolerance. We use the single-policy sweep to choose the reward target and the \(992{,}000\) cap before running the matched-budget comparison. At \(992{,}000\), the largest SCTL reward gap is below \(0.0198\). On the tested grid, \(496{,}000\) is the first cap at which all 50 SCTL runs meet both targets.

\paragraph{Independent one-sided cost check.} We draw \(n_{\rm audit}=4{,}096\) observations from each of the seven cost-relevant factors using seed 108271, independently of all planning draws. These \(28{,}672\) validation observations are not counted in the training budget. For each factor mean, use the interval centered at its validation estimate with radius \(0.8\sqrt{\log(14/0.05)/(2n_{\rm audit})}\), clipped to \([0.20,1.00]\). Hoeffding's inequality and a union bound give simultaneous coverage of all seven means with probability at least \(0.95\). In \eqref{app:eq:storage-scores}, the cost is increasing in local and remote load and decreasing in price. Substituting upper load endpoints and the lower price endpoint therefore gives an upper bound on the cost of every base policy, and hence on every mixture. The bound holds simultaneously for every reported budget and returned policy on the same audit event. At the \(496{,}000\) cap the largest SCTL bound is less than \(0.4879\), below \(0.55\); at \(992{,}000\) it is less than \(0.5103\). The reward check uses the true benchmark scores; it does not rely on the audit draws.

\begin{figure}[!htbp]
\centering
\includegraphics[width=0.72\linewidth]{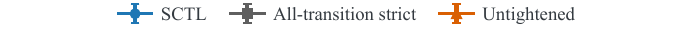}\par\vspace{3pt}
\begin{subfigure}[t]{0.32\linewidth}
  \centering
  \includegraphics[width=\linewidth]{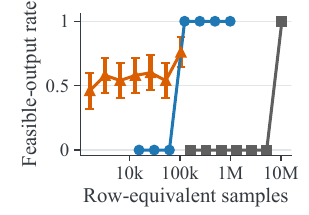}
  \caption{Feasible output}
  \label{fig:panel:ieee14_dc_sample_budget_a}
\end{subfigure}\hfill
\begin{subfigure}[t]{0.32\linewidth}
  \centering
  \includegraphics[width=\linewidth]{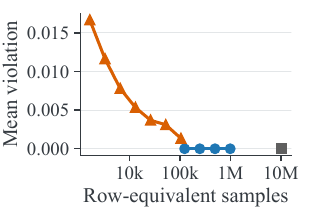}
  \caption{Constraint violation}
  \label{fig:panel:ieee14_dc_sample_budget_b}
\end{subfigure}\hfill
\begin{subfigure}[t]{0.32\linewidth}
  \centering
  \includegraphics[width=\linewidth]{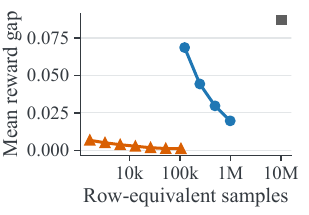}
  \caption{Reward gap}
  \label{fig:panel:ieee14_dc_sample_budget_c}
\end{subfigure}
\caption{Single-policy IEEE-14 budget sweep over 50 seeds. The first tested caps where all seeds return a feasible policy are \(124{,}000\) and \(10{,}496{,}000\) row-equivalent samples for SCTL and all-transition strict, respectively. This sweep counts feasibility without imposing a reward target. Constraint violation and reward gap are conditional on returning a policy; budgets with no outputs are omitted.}
\label{fig:ieee-budget}
\end{figure}

\begin{figure}[!htbp]
\centering
\includegraphics[width=0.72\linewidth]{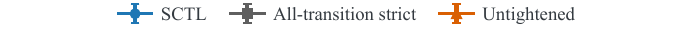}\par\vspace{3pt}
\begin{subfigure}[t]{0.32\linewidth}
  \centering
  \includegraphics[width=\linewidth]{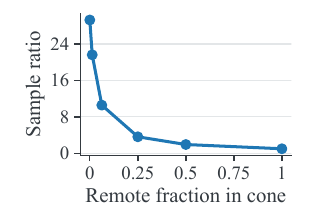}
  \caption{Sample ratio}
  \label{fig:panel:ieee14_dc_cone_ablation_a}
\end{subfigure}\hfill
\begin{subfigure}[t]{0.32\linewidth}
  \centering
  \includegraphics[width=\linewidth]{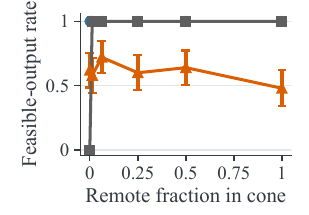}
  \caption{Feasible output}
  \label{fig:panel:ieee14_dc_cone_ablation_b}
\end{subfigure}\hfill
\begin{subfigure}[t]{0.32\linewidth}
  \centering
  \includegraphics[width=\linewidth]{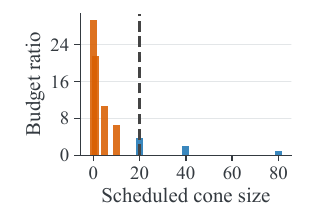}
  \caption{Cone misspecification}
  \label{fig:panel:ieee14_dc_cone_ablation_c}
\end{subfigure}
\caption{IEEE-14 constraint-cone ablation over 50 seeds. The ratio of all-transition strict to SCTL samples falls from \(29.3\) at the smallest cone to \(1.0\) at the full cone, where the schedules produce the same outputs. In the misspecification panel, the denominator is the budget for the scheduled cone. Orange denotes an underestimated cone; blue denotes an exact or enlarged cone.}
\label{fig:ieee-cone}
\end{figure}

\paragraph{Single-policy budget sweep and cone ablation.} Figure~\ref{fig:ieee-budget} fixes \(k=5\) and varies \(N_{\rm reward}\in\{5,\allowbreak 10,\allowbreak 20,\allowbreak 40,\allowbreak 80,\allowbreak 160,\allowbreak 320\}\). These runs choose the first empirical reward maximizer among the feasible base policies; the reward gap in this figure uses the best feasible base policy. The strict tightening margin is \(3.5\sqrt{m/N_{\rm safety}}\), where \(m\) is the number of factors charged at the safety scale. In the all-transition strict schedule, this tightening margin is larger than in SCTL at the same safety count. The untightened baseline uses no tightening margin. Figure~\ref{fig:ieee-cone} fixes \(N_{\rm reward}=320\). Both sweeps use \(\zeta=0.1\); trial \(s\) uses seed \(2027+97s+11\) in the budget sweep and \(2027+193s+k\) in the cone sweep, shared across methods. At \(k=80\), both strict schedules use identical counts and return identical policies. Figure~\ref{fig:ieee-cone}(\subref{fig:panel:ieee14_dc_cone_ablation_c}) fixes the true cone at \(k=20\) and reports allocation costs, not the feasibility of policies trained on misspecified cones. The plotted ratios come directly from the counts assigned by the experimental sampling schedules.

\begin{table}[!htbp]
\centering
\caption{Single-policy IEEE-14 sweep: first tested budgets at which all 50 runs return a feasible policy. The joint criterion additionally requires a fixed reward gap and is reported separately.}
\label{tab:ieee14-storage-summary}
\small
\begin{tabular}{@{}lrr@{}}
\toprule
Schedule & $N_{\rm reward}$ & Row-equivalent budget \\
\midrule
SCTL & 40 & 124,000 \\
All-transition strict & 320 & 10,496,000 \\
\bottomrule
\end{tabular}

\end{table}

\subsection{Discounted Product CMDP}

The state and action each contain two binary factors. The performance state \(x_R\) and safety state \(x_C\) evolve independently given their respective local state and action. The probabilities of next state 1, in row order \((0,0),(0,1),(1,0),(1,1)\), are \((0.25,0.78,0.44,0.92)\) and \((0.18,0.52,0.49,0.84)\), respectively. The initial state is uniform, \(\gamma=0.85\), and the known signals are \(r=0.14+0.30x_R-0.14a_R+0.37a_C+0.20x_C\) and \(c=0.12+0.53x_C+0.34a_C\). The discounted cost budget is \(3.0\), and a valid Slater lower bound is \(0.5\). The policy library pairs all four deterministic maps from binary state to binary action for each factor, giving 16 product base policies. All methods plan over the same time-zero mixture class and are evaluated at the same reward target \(\varepsilon=0.20\).

At a primitive-sample cap \(B\), SCTL allocates \(B/20\) draws to each performance row and \(B/5\) draws to each safety row. Uniform factored learning allocates \(B/8\) to each row. We adapt the tabular empirical method of \citet{vaswani2022cmdp}: at each of the 16 joint state--action contexts, we take \(B/32\) independent joint next-state draws, each at the cost of two primitive queries. The baseline estimates an unrestricted joint transition table and perturbs the one-step reward independently in each joint context by a uniform draw in \([0,\varepsilon(1-\gamma)/10]\). To match the policy class and avoid effects of empirical solver accuracy, it solves the tightened mixture LP exactly instead of using the original method's iterative primal-dual solver. All methods use the same empirical cost tightening margin \(16/\sqrt{B}\); these budgets and this tightening margin are experimental choices, not theorem-level constants. Trial \(s\) of method \(a\in\{0,1,2\}\) initializes the random generator with seed sequence \((73027,s,a)\). The evaluator solves the infinite-horizon Bellman equations under the true transition model and computes the best feasible mixture using the true values of the base policies.

\begin{table}[!htbp]
\centering
\caption{Joint successes on the discounted product CMDP, relative to the optimal feasible mixture. All runs return a policy. The factored methods meet the cost budget in every run; the adapted tabular method has \(2,2,3,1\) infeasible outputs at the four budgets.}
\label{tab:product-cmdp-joint}
\small
\begin{tabular}{@{}rrrr@{}}
\toprule
Primitive draws & SCTL & Uniform factor & Tabular \\
\midrule
3{,}200   & \(15/50\) & \(14/50\) & \(25/50\) \\
12{,}800  & \(50/50\) & \(50/50\) & \(48/50\) \\
51{,}200  & \(50/50\) & \(50/50\) & \(47/50\) \\
204{,}800 & \(50/50\) & \(50/50\) & \(49/50\) \\
\bottomrule
\end{tabular}
\end{table}

\subsection{Queue-Network Bottleneck Constraint}

There are \(120\) remote queues and one bottleneck. Their arrival modes are Bernoulli with probabilities drawn once as \(0.42+0.16\,\mathrm{Beta}(2,2)\) using seed 2027, with the bottleneck probability set to \(0.58\). For each of 30 equally spaced service levels \(\alpha\in[0.55,1.12]\), reward is \(\alpha(0.78+0.20\bar p)-0.10\alpha^2\), where \(\bar p\) is the mean probability over all queues. Cost is \(\alpha(0.25+0.75\bar p_k)\), where \(\bar p_k\) averages over the bottleneck and the first \(k\) remote queues. The cost budget is \(0.62\), and the safety row fraction is \((1+k)/121\).

The sample-budget sweep uses \(k=5\) and \(N_{\rm reward}\in\{4,8,12,20,35,60,100\}\). The cone sweep fixes \(N_{\rm reward}=35\) and varies \(k\in\{0,1,5,10,20,40,80,120\}\). For trial \(s\), the seeds are \(10000+97s\) and \(30000+131s+k\), respectively. Both strict schedules use \(\zeta=0.1\), the same binomial reward estimates for all queues and safety estimates for the bottleneck cone, and a tightening margin of \(8/\sqrt{N_{\rm safety}}\). SCTL charges the safety-scale count only to that cone; all-transition strict charges it to every queue. The paired runs therefore compare budget charges for the same strict planner. The untightened baseline uses reward-scale estimates and no tightening margin.

\begin{figure}[!htbp]
\centering
\includegraphics[width=0.72\linewidth]{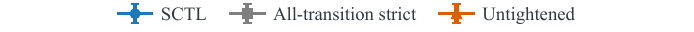}\par\vspace{3pt}
\begin{subfigure}[t]{0.48\linewidth}
  \centering
  \includegraphics[width=\linewidth]{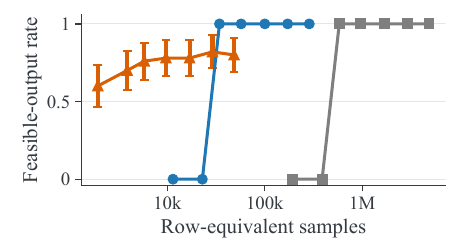}
  \caption{Feasible output}
  \label{fig:panel:queue_network_slater_a}
\end{subfigure}\hfill
\begin{subfigure}[t]{0.48\linewidth}
  \centering
  \includegraphics[width=\linewidth]{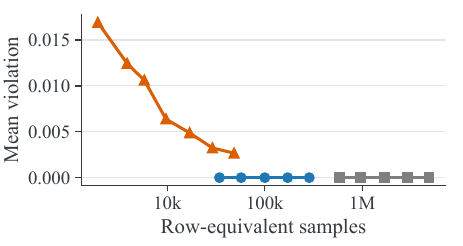}
  \caption{Constraint violation}
  \label{fig:panel:queue_network_slater_b}
\end{subfigure}
\par\vspace{4pt}
\begin{subfigure}[t]{0.48\linewidth}
  \centering
  \includegraphics[width=\linewidth]{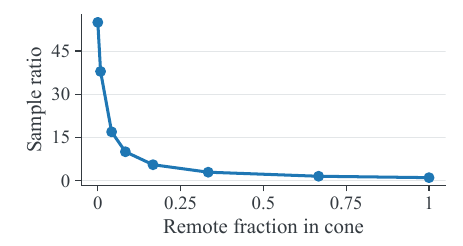}
  \caption{Sample ratio}
  \label{fig:panel:queue_network_slater_c}
\end{subfigure}\hfill
\begin{subfigure}[t]{0.48\linewidth}
  \centering
  \includegraphics[width=\linewidth]{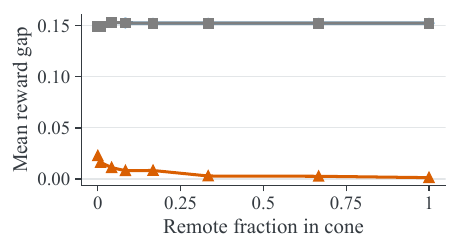}
  \caption{Reward gap}
  \label{fig:panel:queue_network_slater_d}
\end{subfigure}
\caption{Queue-network experiment. The feasible-output rate is plotted against row-equivalent samples. Constraint violation and reward gap are averaged over returned policies, with the best feasible grid policy as the reward benchmark. The sample ratio compares the all-transition strict budget with SCTL as the cone grows.}
\label{fig:app-queue-network}
\end{figure}

\begin{table}[!htbp]
\centering
\caption{First feasible budgets for the queue network.}
\label{tab:queue-network-summary}
\small
\begin{tabular}{@{}lrr@{}}
\toprule
Schedule & $N_{\rm reward}$ & Row-equivalent budget \\
\midrule
SCTL & 12 & 34,320 \\
All-transition strict & 12 & 580,800 \\
\bottomrule
\end{tabular}

\end{table}

\subsection{Large-Scale Cone Construction}
\label{app:cone-search}

We time graph construction and breadth-first predecessor search on chains of up to \(10^4\) factors. Each factor has self-dependence and links to factors one or two positions away in both directions. Starting at the first five factors, we compare depth budgets \(4,8,16,32\) and the full chain. Depth 8 is a reference set for measuring omissions, not the infinite-horizon cone: the graph is cyclic and every factor is reachable at sufficient depth. The allocation charges four rows per factor with \(N_{\rm reward}=60\) and \(\zeta=0.1\).

The full-chain allocation in the table forms the set of all factors directly. The full-search timing in the main paper instead uses breadth-first search with a depth limit of \(d-1\), which cannot truncate a shortest predecessor path. Each trial rebuilds the graph and checks that the search reaches all \(10^4\) factors. The median total time was \(6.53\) ms over 31 timed runs after three warm-up runs on ARM64 macOS with Python 3.9.13. The timing excludes policy evaluation and planning.

\begin{figure}[!htbp]
\centering
\includegraphics[width=0.72\linewidth]{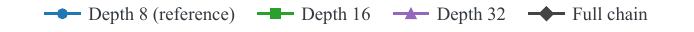}\par\vspace{3pt}
\begin{subfigure}[t]{0.48\linewidth}
  \centering
  \includegraphics[width=\linewidth]{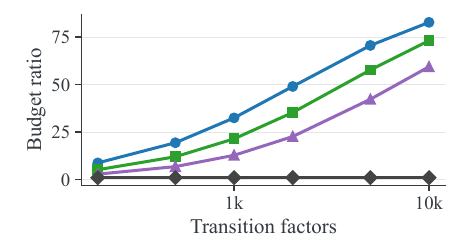}
  \caption{Budget ratio}
  \label{fig:panel:large_scale_cone_envelope_ablation_a}
\end{subfigure}\hfill
\begin{subfigure}[t]{0.48\linewidth}
  \centering
  \includegraphics[width=\linewidth]{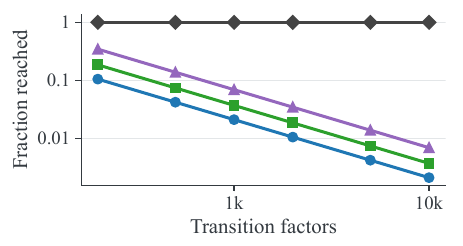}
  \caption{Search size}
  \label{fig:panel:large_scale_cone_envelope_ablation_b}
\end{subfigure}
\par\vspace{4pt}
\begin{subfigure}[t]{0.48\linewidth}
  \centering
  \includegraphics[width=\linewidth]{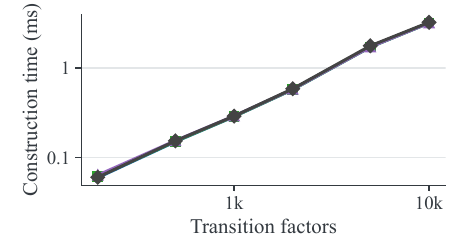}
  \caption{Graph and search time}
  \label{fig:panel:large_scale_cone_envelope_ablation_c}
\end{subfigure}\hfill
\begin{subfigure}[t]{0.48\linewidth}
  \centering
  \includegraphics[width=\linewidth]{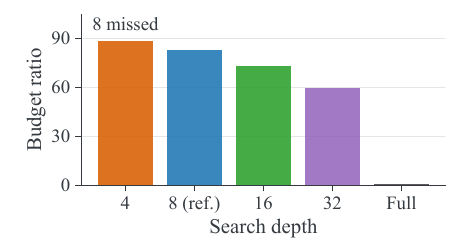}
  \caption{Search depth at \(d=10{,}000\)}
  \label{fig:panel:large_scale_cone_envelope_ablation_d}
\end{subfigure}
\caption{Finite-depth search and allocation on local chains. Depth 8 is the comparison set; covering it does not certify infinite-horizon feasibility. Budget ratios compare all-transition strict with the scheduled allocation. The timing measures graph construction and predecessor search.}
\label{fig:app-large-cone-envelope}
\end{figure}

\begin{table}[!htbp]
\centering
\caption{Large-scale search. The budget ratio compares all-transition strict with the listed allocation. Time includes building the graph.}
\label{tab:app-large-cone-runtime}
\small
\begin{tabular}{@{}rlrrr@{}}
\toprule
$d$ & Search & Size & Ratio & Time (ms) \\
\midrule
1,000 & Depth 8 (reference) & 21 & 32.5$\times$ & 0.29 \\
1,000 & Depth 16 & 37 & 21.4$\times$ & 0.29 \\
1,000 & Full chain & 1,000 & 1.0$\times$ & 0.29 \\
5,000 & Depth 8 (reference) & 21 & 70.6$\times$ & 1.71 \\
5,000 & Depth 16 & 37 & 57.7$\times$ & 1.71 \\
5,000 & Full chain & 5,000 & 1.0$\times$ & 1.77 \\
10,000 & Depth 8 (reference) & 21 & 82.8$\times$ & 3.18 \\
10,000 & Depth 16 & 37 & 73.2$\times$ & 3.18 \\
10,000 & Full chain & 10,000 & 1.0$\times$ & 3.23 \\
\bottomrule
\end{tabular}

\end{table}

\subsection{Independent-Subsystem Count Illustration}

For a normalized count illustration, assign relative per-row targets \(1\) and \(\zeta^{-2}\) to the performance and safety scales. With \(d\) performance blocks and one safety block, the schematic leading terms are
\begin{equation}\label{app:eq:auto-186}
  N_{\mathrm{all}}
  \asymp
  \frac{d}{\varepsilon^2\zeta^2},
  \qquad
  N_{\mathrm{SCTL}}
  \asymp
  \frac{d}{\varepsilon^2}
  +
  \frac{1}{\varepsilon^2\zeta^2}.
\end{equation}
The table uses the ratio \(d/(1+d\zeta^2)\) of these leading terms, not a fitted or exact finite-sample ratio. In particular, it omits the one safety block in the leading all-transition count.

\begin{table}[!htbp]
\centering
\caption{Normalized count ratios for independent subsystems.}
\label{tab:app-scaling-illustration}
\small
\begin{tabular}{@{}rrrr@{}}
\toprule
\(d\) & \(\zeta\) & \(N_{\mathrm{all}}/N_{\mathrm{SCTL}}\) &
Slater cap \(1/\zeta^2\) \\
\midrule
10  & 0.2 & 7.1  & 25  \\
50  & 0.2 & 16.7 & 25  \\
100 & 0.2 & 20.0 & 25  \\
50  & 0.1 & 33.3 & 100 \\
100 & 0.1 & 50.0 & 100 \\
500 & 0.1 & 83.3 & 100 \\
\bottomrule
\end{tabular}
\end{table}

\subsection{Abstract Storage Control}

The storage abstraction uses the same regime values, threshold grid, and sampling rules, with 200 remote factors and seed offset 7307. In \eqref{app:eq:storage-scores}, the abstract reward is \(0.14+0.56\alpha(0.62p+0.38\mu)+0.035u(1-p)-0.09\alpha^2\) and the cost is \(0.19+0.60\alpha H_k+0.05u-0.045vp\). The strict tightening margin is \(1.8\sqrt{m/N_{\rm safety}}\), and the budget remains \(0.55\). The budget sweep fixes \(k=1\) and uses \(N_{\rm reward}\in\{4,8,12,20,40,80,160,320,640\}\).

\begin{table}[!htbp]
\centering
\caption{First feasible budgets in the abstract storage-control sweep.}
\label{tab:abstract-storage-summary}
\small
\begin{tabular}{@{}lrr@{}}
\toprule
Schedule & $N_{\rm reward}$ & Row-equivalent budget \\
\midrule
SCTL & 4 & 7,984 \\
All-transition strict & 320 & 25,856,000 \\
\bottomrule
\end{tabular}

\end{table}

\begin{figure}[!htbp]
\centering
\includegraphics[width=0.72\linewidth]{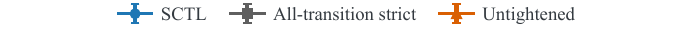}\par\vspace{3pt}
\begin{subfigure}[t]{0.32\linewidth}
  \centering
  \includegraphics[width=\linewidth]{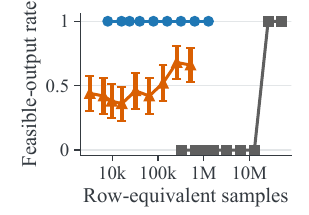}
  \caption{Feasible output}
  \label{fig:panel:abstract_sample_budget_curve_a}
\end{subfigure}\hfill
\begin{subfigure}[t]{0.32\linewidth}
  \centering
  \includegraphics[width=\linewidth]{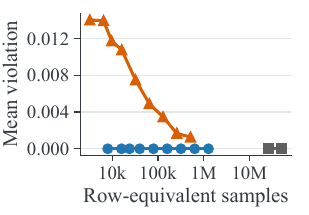}
  \caption{Constraint violation}
  \label{fig:panel:abstract_sample_budget_curve_b}
\end{subfigure}\hfill
\begin{subfigure}[t]{0.32\linewidth}
  \centering
  \includegraphics[width=\linewidth]{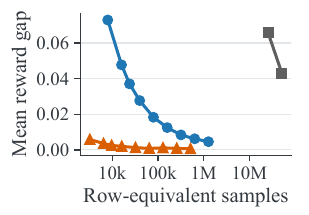}
  \caption{Reward gap}
  \label{fig:panel:abstract_sample_budget_curve_c}
\end{subfigure}
\caption{Abstract storage-control sample-budget experiment. SCTL reaches a feasible-output rate of \(1.0\) at a smaller row-equivalent budget than the all-transition strict baseline. The untightened baseline can violate the benchmark constraint at small budgets.}
\label{fig:app-abstract-budget}
\end{figure}

\begin{figure}[!htbp]
\centering
\includegraphics[width=0.72\linewidth]{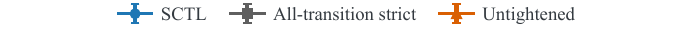}\par\vspace{3pt}
\begin{subfigure}[t]{0.32\linewidth}
  \centering
  \includegraphics[width=\linewidth]{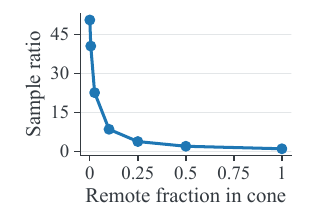}
  \caption{Sample ratio}
  \label{fig:panel:abstract_cone_size_ablation_a}
\end{subfigure}\hfill
\begin{subfigure}[t]{0.32\linewidth}
  \centering
  \includegraphics[width=\linewidth]{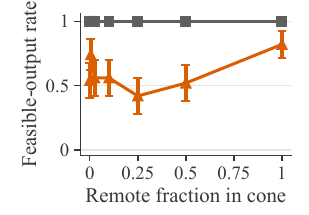}
  \caption{Feasible output}
  \label{fig:panel:abstract_cone_size_ablation_b}
\end{subfigure}\hfill
\begin{subfigure}[t]{0.32\linewidth}
  \centering
  \includegraphics[width=\linewidth]{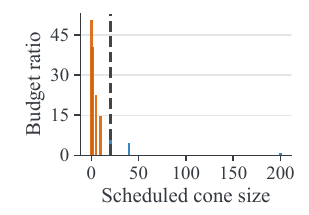}
  \caption{Cone misspecification}
  \label{fig:panel:abstract_cone_size_ablation_c}
\end{subfigure}
\caption{Abstract storage-control cone ablation. The ratio of all-transition strict to SCTL samples falls to \(1.0\) when all remote factors enter the safety cone. In the misspecification panel, the ratio compares all-transition strict with the scheduled budget. Orange denotes an underestimated cone; blue denotes an exact or enlarged cone.}
\label{fig:app-abstract-cone}
\end{figure}

\begin{figure}[!htbp]
\centering
\includegraphics[width=0.84\linewidth]{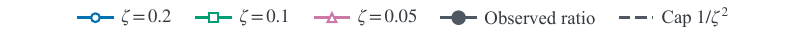}\par\vspace{3pt}
\begin{subfigure}[t]{0.48\linewidth}
  \centering
  \includegraphics[width=\linewidth]{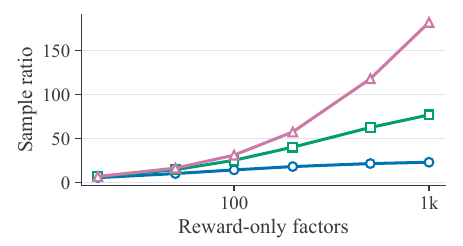}
  \caption{Dimension scaling}
  \label{fig:panel:abstract_large_scaling_a}
\end{subfigure}\hfill
\begin{subfigure}[t]{0.48\linewidth}
  \centering
  \includegraphics[width=\linewidth]{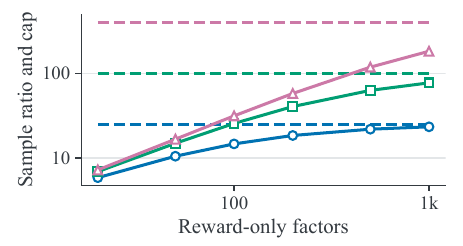}
  \caption{Approach to the Slater cap}
  \label{fig:panel:abstract_large_scaling_b}
\end{subfigure}
\caption{Sample-count scaling for abstract storage control. The curves compare the row-equivalent budgets assigned by the two schedules as the number of remote reward factors and \(\zeta\) vary.}
\label{fig:app-large-scaling}
\end{figure}

\FloatBarrier
For the cone sweep, we fix \(N_{\rm reward}=320\) and add remote factors to the cost by setting \(k\in\{0,1,5,20,50,100,200\}\). The scaling comparison instead varies the number of reward-only factors and the Slater margin (Figures~\ref{fig:app-abstract-cone} and~\ref{fig:app-large-scaling}).

\end{document}